\documentclass[10pt,twocolumn]{article}
\usepackage[margin=0.75in]{geometry}
\usepackage{times}
\usepackage[T1]{fontenc}
\usepackage{microtype}
\usepackage{graphicx}
\usepackage{booktabs}
\usepackage{multirow}
\usepackage{amsmath,amssymb}
\usepackage{xcolor}
\usepackage[numbers,sort&compress]{natbib}
\usepackage{subcaption}
\usepackage[breakable]{tcolorbox}
\usepackage{enumitem}
\usepackage[hidelinks]{hyperref}
\usepackage[capitalise,nameinlink]{cleveref}

\newcommand{\up}{$\uparrow$}
\newcommand{\down}{$\downarrow$}

\title{From Diffusion to Real Time: A Character-Agnostic Recipe for Distilling\\
Audio-Driven Talking-Head Video into Small Autoregressive Avatars}
\author{Andrija Petrovi\'c$^{1,3,*}$ \enspace Milo\v{s} Mili\'cevi\'c$^{1,3}$ \enspace Emilija Stevanovi\'c$^{1,3}$\\[2pt]
Vasilije Todorovi\'c$^{2,3}$ \enspace Andreja Andreji\'c$^{1,3}$\\[6pt]
{\small $^{1}$University of Belgrade, Faculty of Organizational Sciences, Jove Ili\'ca 154, 11000 Belgrade, Serbia}\\
{\small $^{2}$University of Belgrade, Faculty of Mathematics, Studentski trg 16, 11000 Belgrade, Serbia}\\
{\small $^{3}$Factory Group, Bulevar Mihajla Pupina 115a, 11070 Belgrade, Serbia}\\[2pt]
{\small $^{*}$Corresponding author: \texttt{andrija.petrovic@fon.bg.ac.rs}}}
\date{}

\begin{document}
\maketitle

\begin{abstract}
Audio-driven video diffusion models such as InfiniteTalk produce convincing talking-head video, but they need
several GPU-seconds for every second of output and cannot drive an interactive avatar. We present a recipe that
distils a few hours of a teacher's renders of one character into a 6.6\,M-parameter autoregressive step model that
generates the full $416\times720$ frame from speech alone, at about 13$\times$ real time\ 
on a single GPU and with
dozens of concurrent real-time streams per GPU after TensorRT compilation. The recipe is identical for every
character and needs no landmarks, no 3D model and no per-character tuning: (i) an autoencoder at 5 latents per second whose encoder sees a five-frame
window and whose decoder renders the five frames between two latents at the teacher's 25\,fps, (ii) head stabilisation, so that the step model predicts appearance and the mouth
rather than the head position, which speech does not determine, (iii) an L1 step model trained free-running over the
latent grid, (iv) a mouth expert, trained with lip-sync and perceptual losses, whose output is used only for drawing
the mouth and never re-enters the history, and (v) a reference decoder that sees the character's still image and is
trained adversarially against discriminators on frozen DINOv3 features, together with a temporal-consistency loss.
We evaluate on six characters --- two studio presenters, two photorealistic synthetic people, a stylised CGI
character and an anime character --- with full-reference, distributional, lip-sync and temporal metrics on every
validation clip, and compare with open-source lip-sync and talking-head methods. On the four characters trained with
the full recipe, lip-sync confidence, measured with a SyncNet trained on the teacher's renders, exceeds the teacher's on every character, and the reference decoder raises
facial detail from 0.60 to 0.87 of the teacher's while halving FID. The face-detector-based methods we
compare with cannot process the anime character without manual help, whereas the recipe applies unchanged. A single
decoder stage nearly matches a hand-tuned four-stage schedule. We also trace uneven, frame-wise motion of
the student to two choices in the data --- lowering the teacher's frame rate by dropping frames, and encoding
keyframes only --- and show that an encoder which sees a five-frame window at the native 25\,fps makes the mouth
motion as even as the teacher's and raises its speed from 0.70 to 0.82 of the teacher's. Code and an end-to-end training pipeline
accompany the paper.
\end{abstract}

\section{Introduction}
Talking-head generation from speech has moved from mouth in-painting~\cite{wav2lip,musetalk} and 3D-coefficient
models~\cite{sadtalker} to large audio-conditioned video diffusion models~\cite{emo,hallo,latentsync,infinitetalk}.
The latter produce natural head motion, expressions and long, stable sequences, but every second of video costs
several GPU-seconds of sampling with a multi-billion-parameter backbone~\cite{wan}. Conversational agents,
customer-service avatars and live dubbing need the opposite trade-off: one fixed character, many simultaneous
streams, and latency of a fraction of a second.

For a fixed character this trade-off can be changed by \emph{distillation}~\cite{kd}: the teacher renders hours of the
character speaking, and a small student learns to reproduce the video from the audio alone. The student need not
generalise across identities, which keeps it small, and the teacher supplies as much perfectly paired, consistent
data as needed. The difficulty lies in what the student is asked to predict. Many aspects of a talking head are
not determined by speech --- where the head is, when the eyes move, small changes of expression --- and a regression
student averages over them. On a small bust the average is benign; on a close-up, the average over head positions
is a blurred face, and the blur feeds back through the autoregressive history.

\begin{figure*}[t]
\centering
\includegraphics[width=\textwidth]{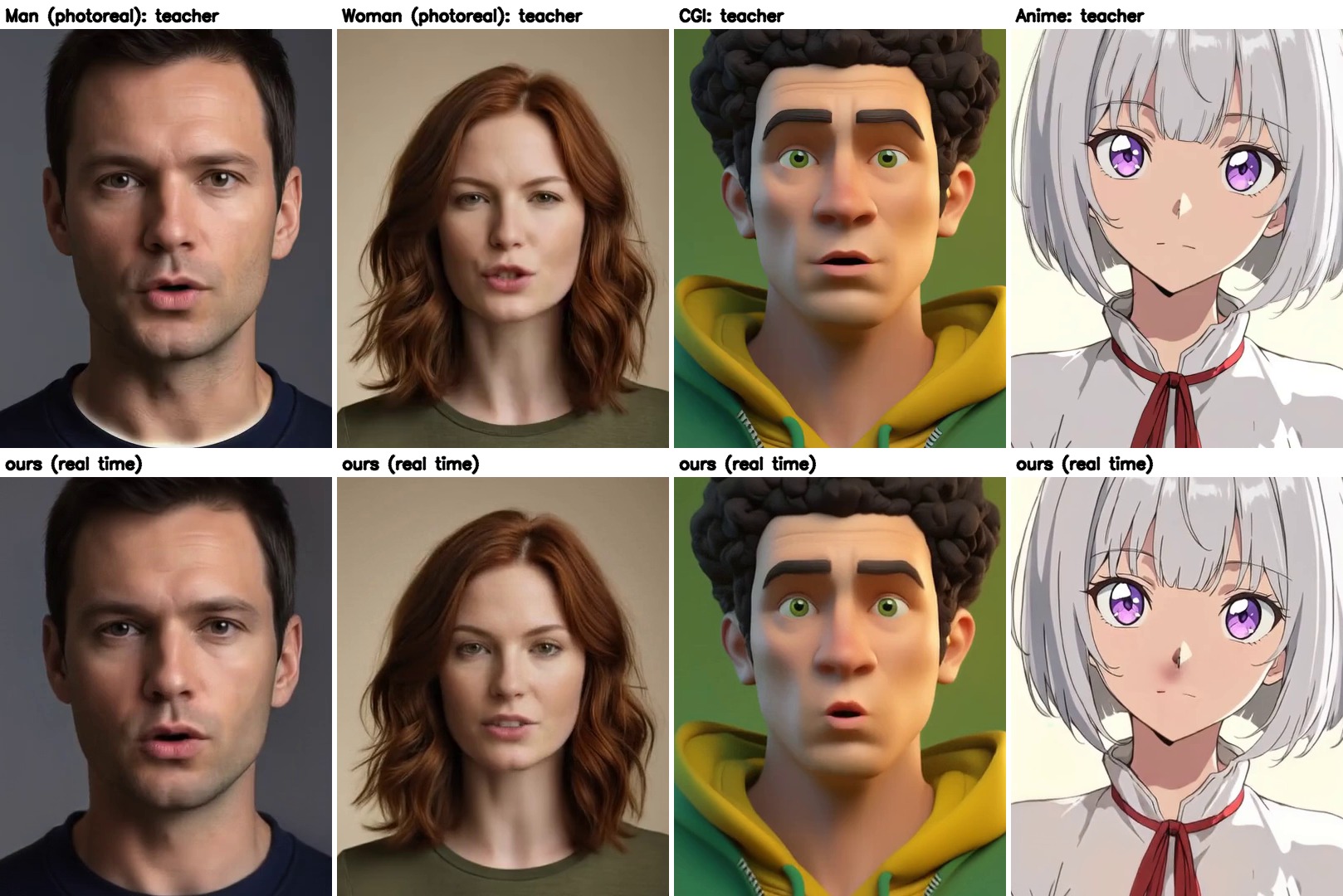}
\caption{The four new characters. Top: teacher (InfiniteTalk) frame; bottom: our real-time student at the same
moment of a held-out clip, generated from the audio alone (the student's head follows the teacher's head track so
that the two can be compared frame by frame). The recipe and all hyper-parameters are identical for all characters.}
\label{fig:all}
\end{figure*}

We found that a recipe tuned on two studio presenters failed on new characters with larger faces and stronger head
motion: the student was blurred from the first second and drifted within a minute. This paper describes the
character-agnostic recipe that resulted from fixing this, and evaluates it on six characters of very different
appearance (\cref{fig:all}). Our contributions are:
\begin{itemize}
\item A complete distillation recipe from teacher renders to a real-time avatar (6.6\,M-parameter step model,
      full $416\times720$ frame) that uses \emph{the same settings for every character}.
\item \textbf{Head stabilisation} for the student: training on frames aligned to the character's still image and
      moving the output back along a real head track, which removes head position from what the student must
      predict. We show that the interpolation of the two warps is critical: a bilinear round trip keeps less than
      half of the detail of a frame, a Lanczos round trip 93\,\%.
\item A \textbf{hybrid} of the step model and a \textbf{mouth expert}: a lip-sync-trained copy of the step model
      whose prediction is used only for drawing the mouth region and never enters the history, which combines the
      stability of L1 rollouts with expert lip sync.
\item A \textbf{reference decoder}, conditioned on the character's still image and trained against projected
      discriminators on frozen DINOv3 features~\cite{dinov3,projectedgan,add} with a temporal-consistency loss. We
      show that the usual spectrally normalised PatchGAN~\cite{pix2pix,sn} barely learns to separate student frames
      from teacher frames, whereas the DINOv3 discriminator does, and that a single stage nearly matches
      a hand-tuned four-stage schedule.
\item A \textbf{temporal-window encoder at the teacher's native frame rate}: each latent is computed from five
      frames around its keyframe, so that it also carries the motion between keyframes. We show that keyframe-only
      latents and frame dropping make the student's motion step from keyframe to keyframe, which no loss weight
      removes, and that the window encoder restores even motion (\cref{sec:window}).
\item An evaluation protocol for free-running students that are spatially registered to the teacher (via the
      teacher's own head track), with full-reference, distributional, lip-sync and temporal metrics, and an
      end-to-end automatic training pipeline (data preparation, automatic face-region localisation, all stages).
\end{itemize}

\section{Related work}
\paragraph{Audio-driven talking heads.} Wav2Lip~\cite{wav2lip} in-paints the mouth of an existing video under the
supervision of a pretrained lip-sync expert~\cite{syncnet}; MuseTalk~\cite{musetalk} and LatentSync~\cite{latentsync}
do the same in a latent space, the latter with diffusion. SadTalker~\cite{sadtalker} predicts 3D motion coefficients
and animates a single image. Diffusion models conditioned on audio, such as EMO~\cite{emo}, Hallo~\cite{hallo} and
InfiniteTalk~\cite{infinitetalk} (built on Wan~\cite{wan}), generate the whole frame including head and body motion
and reach the highest realism, at a high computational cost. Person-specific models based on NeRF or Gaussian
splatting~\cite{adnerf,geneface,talkinggaussian} are fast at inference but need a real video of the person and a
3D-consistent face, and do not apply to drawn or stylised characters. Our student is also person-specific, but it is
trained on teacher renders, works directly in 2D on any style and needs no face model.

\paragraph{Distillation and adversarial training.} Knowledge distillation~\cite{kd} trains a small model on the
outputs of a large one. Adversarial diffusion distillation~\cite{add} combines distillation with a discriminator on
frozen DINOv2~\cite{dinov2} features, following projected GANs~\cite{projectedgan} and StyleGAN-T~\cite{stylegant};
frozen self-supervised features make the discriminator strong from the start. We apply the same idea with
DINOv3~\cite{dinov3} to a decoder that must turn averaged latents into sharp frames, together with
DiffAugment~\cite{diffaug} and the LPIPS perceptual loss~\cite{lpips}.

\paragraph{Autoregressive generation.} A model that consumes its own outputs drifts unless it is trained on them
\cite{scheduledsampling}. We train the step model through several of its own predictions and keep the one component
that cannot be trained to be stable in this way, the mouth expert, out of the history. We also tried flow
matching~\cite{flowmatching,rectifiedflow} for the step model to avoid regression to the mean; it produced sharper
frames but under-articulated the mouth; we instead remove head motion from the prediction target.

\section{Method}
\Cref{fig:pipeline} summarises the recipe. Every stage is trained per character, except the autoencoder, the audio
features and the lip-sync expert, which are shared by all characters of a data set.

\begin{figure}[t]
\centering\small
\setlength{\fboxsep}{3pt}
\fbox{\begin{minipage}{0.95\columnwidth}
\textbf{Shared}: teacher renders $\rightarrow$ 25 fps frames, regions $\rightarrow$ window AE $\mid$ Whisper
features $\mid$ SyncNet\\[2pt]
\textbf{Per character}: ECC head track \& aligned frames $\rightarrow$ latents $\rightarrow$
\textbf{S1}: L1 step model (6\,h) $\rightarrow$ \textbf{M}: mouth expert (12 GPU-h) $\rightarrow$
\textbf{D}: reference decoder + DINOv3 discriminators + temporal loss (3\,h)\\[2pt]
\textbf{Inference}: audio $\rightarrow$ Whisper window $\rightarrow$ step model (history) + mouth expert (mouth
only) $\rightarrow$ decoder (5 frames / latent) $\rightarrow$ head track $\rightarrow$ frame
\end{minipage}}
\caption{The recipe. Times are on one NVIDIA H200; settings are the same for every character.}
\label{fig:pipeline}
\end{figure}

\subsection{Data}
The teacher renders clips of 20\,s to 3\,min from a still image of the character and an audio track. Video is
kept at the teacher's 25\,fps at $416\times720$; we keep the full frame, since hair, ears and shoulders are part of the
character. Every 25th clip of each character and language is held out for validation.

\subsection{Autoencoder}
A convolutional VAE-style encoder~\cite{vae,ldm} computes a $16\times90\times52$ latent (stride 8) for every fifth
frame (keyframes, 5 latents per second); the decoder receives two consecutive latents
$z_j, z_{j+1}$ and a phase $p\in\{0,1,2,3,4\}$ and renders frame $5j+p$. The step model thus runs at 5\,Hz while the
output is 25\,fps. The encoder sees a window of five frames around each keyframe (\cref{sec:window}). The autoencoder is
trained for 6\,h with L1, LPIPS~\cite{lpips} and a small KL term.

\subsection{Audio features}
For latent $j$ (time $0.2j$\,s), a 2\,s window of 16\,kHz audio ending $0.6$\,s after $0.2j$ is encoded with the
Whisper-tiny encoder~\cite{whisper}; the last 40 frames ($-0.2$ to $+0.6$\,s, 384 channels) form the audio condition
of the step model. The look-ahead matches the teacher, whose mouth leads the sound by about 100\,ms.

\subsection{Step model and free-running L1 training}
\label{sec:step}
The step model is a U-Net~\cite{unet} over the latent grid ($90\times52\rightarrow45\times26\rightarrow23\times13$
and back) with cross-attention to the audio tokens at the two coarse levels and self-attention at the coarsest
(6.6\,M parameters). It receives the last 8 normalised latents (1.6\,s) and a character embedding and predicts the
change of the newest latent. It is trained with an L1 loss (mouth rows weighted $\times4$) through 4 of its own
predictions, with Gaussian noise on the history; we keep the checkpoint with the lowest free-running error over
30\,s of held-out clips. A live session starts from the character's \emph{canonical latent}, the mean of the first
latents of its clips (the teacher starts every clip from the same still image). We call the step model trained on
stabilised frames (\cref{sec:stab}) \emph{S1}.

The recipe does not depend on this backbone. A transformer with the same interface and size (6.5\,M parameters) can
take its place: each latent is cut into $4\times4$ patches ($23\times13$ tokens), two temporal blocks attend over the
8 history latents at every position, the result is merged into one token per position, and eight spatial blocks
(width 192, 4 heads) with cross-attention to the audio tokens predict the change of the newest latent, which a
linear layer and a light convolutional head map back to the grid. It is trained with the same loss and the same
free-running schedule; \cref{tab:backbone} compares the two.

\subsection{Head stabilisation}
\label{sec:stab}
A regression model trained on raw frames must predict where the head will be, which speech does not determine; the
L1 optimum is the mean over the possible positions, i.e.\ a blurred face. We therefore remove rigid head motion from
the training data. For every frame, a Euclidean transform (translation and rotation) of the head region to the
character's still image is estimated with ECC~\cite{ecc} at half resolution, initialised from the previous frame
and smoothed over time (Gaussian, $\sigma=1.5$ frames). The step model is trained on the aligned frames; at
inference its frames are moved back along a head track taken from the character's data (for evaluation, the clip's
own track, which registers the student to the teacher). The recipe uses Lanczos interpolation~\cite{lanczos} for the
forward and inverse warps: a bilinear warp there and back keeps only about half of the Laplacian energy of a frame,
Lanczos 93\,\% (\cref{sec:interp}).

\subsection{Mouth expert and hybrid rollout}
The mouth of an L1 step model is well timed but under-articulated. The \emph{mouth expert} is a copy of the step
model (initialised from it, with an additional 64-d AR(1) noise input) trained through 3 of its own steps \emph{and
through the frozen decoder}, with latent L1, pixel L1 (mouth $\times6$), LPIPS on the frame and on the $2\times$
mouth crop, a lip-sync loss from a SyncNet~\cite{syncnet,wav2lip} trained on the teacher data (5-frame mouth windows
against 450\,ms of audio), and small patch discriminators on the frame, eyes and mouth. Models trained in this way
produce lively mouths but drift within one to two minutes when they drive the rollout. In the \emph{hybrid}, S1 runs
the rollout and alone fills the history; the mouth expert predicts the next latent from the same history, and only
its mouth region (a feathered latent mask) replaces that of S1 in the latent that is drawn. The expert's output
never re-enters the history, so its errors cannot accumulate.

\begin{table}[t]\centering\small\setlength{\tabcolsep}{3pt}
\caption{Teacher data per character (InfiniteTalk renders, Serbian + English, 25\,fps, $416\times720$). Wander: mean
absolute deviation of a frame from the clip's mean frame (upper two thirds, 0--255) before $\rightarrow$ after head
stabilisation. Clips shorter than 2.4\,s are not used (one validation clip of the Man and of CGI, three of
Presenter~M).}\label{tab:data}
\resizebox{\columnwidth}{!}{\begin{tabular}{llccc}\toprule
Character & Still image & Train clips / h & Val clips / h & Wander\\\midrule
Presenter M & photograph & 419 / 7.57 & 18 / 0.36 & --\\
Presenter F & photograph & 423 / 7.24 & 18 / 0.34 & --\\
Man & RealVisXL & 202 / 3.83 & 8 / 0.16 & 7.4 $\rightarrow$ 4.9\\
Woman & RealVisXL & 233 / 3.82 & 10 / 0.15 & 6.2 $\rightarrow$ 5.0\\
CGI & SDXL & 203 / 3.87 & 8 / 0.16 & 9.2 $\rightarrow$ 6.5\\
Anime & Animagine XL 4 & 234 / 3.84 & 10 / 0.18 & 14.1 $\rightarrow$ 7.0\\
\bottomrule\end{tabular}}\end{table}

\begin{table*}[t]\centering\small\setlength{\tabcolsep}{3.2pt}
\caption{Recipe stages on the four new characters, all validation clips, free-running from audio. Sharp$_{f/m}$:
detail of the head / mouth box relative to the teacher (1 = teacher). FID on whole frames, FD$_\text{DINO}$ on the
head box. Sync: SyncNet confidence (teacher value in the group title). Lip-r: correlation of mouth opening with
the teacher. Dyn: mouth motion relative to the teacher. ID: DINOv3 cosine similarity to the teacher. Keep: detail
in the last third of a clip relative to the first. Best student row in bold.}\label{tab:main}
\resizebox{\textwidth}{!}{\begin{tabular}{lcccccccccccc}\toprule
Model & Sharp$_f$\up & Sharp$_m$\up & FID\down & FD$_\text{DINO}$\down & LPIPS\down & PSNR\up & SSIM\up & Sync\up & Lip-r\up & Dyn & ID\up & Keep\\\midrule
\multicolumn{13}{l}{\emph{Man (teacher Sync 0.746)}}\\
AE (teacher through AE) & 0.74 & 0.59 & 0.9 & 0.13 & 0.021 & 41.4 & 0.980 & 0.740 & 0.99 & 0.89 & 0.998 & 0.99\\
S1: stabilised L1 & 0.52 & 0.39 & 26.2 & 3.57 & 0.109 & \textbf{26.7} & \textbf{0.912} & 0.705 & 0.79 & 0.58 & 0.971 & 0.95\\
+ mouth expert & 0.63 & 0.64 & 23.4 & 2.52 & 0.104 & 26.6 & 0.911 & \textbf{0.795} & \textbf{0.81} & 0.78 & 0.975 & 0.97\\
+ reference decoder (full recipe) & \textbf{0.99} & \textbf{0.96} & \textbf{9.5} & \textbf{0.60} & \textbf{0.076} & 26.5 & 0.900 & 0.788 & \textbf{0.81} & 0.80 & \textbf{0.985} & 0.99\\
\midrule
\multicolumn{13}{l}{\emph{Woman (teacher Sync 0.764)}}\\
AE (teacher through AE) & 0.67 & 0.68 & 1.6 & 0.17 & 0.024 & 39.8 & 0.974 & 0.751 & 0.99 & 0.86 & 0.998 & 0.99\\
S1: stabilised L1 & 0.47 & 0.52 & 24.6 & 2.45 & 0.102 & \textbf{27.6} & \textbf{0.893} & 0.687 & 0.77 & 0.61 & 0.981 & 0.95\\
+ mouth expert & 0.56 & 0.77 & 20.4 & 1.86 & 0.099 & 27.5 & 0.891 & \textbf{0.802} & \textbf{0.80} & 0.82 & 0.984 & 0.96\\
+ reference decoder (full recipe) & \textbf{0.92} & \textbf{0.85} & \textbf{10.3} & \textbf{0.35} & \textbf{0.069} & 27.4 & 0.881 & 0.796 & \textbf{0.80} & 0.80 & \textbf{0.992} & 0.97\\
\midrule
\multicolumn{13}{l}{\emph{CGI (teacher Sync 0.704)}}\\
AE (teacher through AE) & 0.76 & 0.64 & 0.8 & 0.11 & 0.018 & 38.6 & 0.971 & 0.704 & 0.99 & 0.94 & 0.998 & 0.96\\
S1: stabilised L1 & 0.56 & 0.40 & 17.5 & 2.93 & 0.103 & \textbf{25.8} & \textbf{0.857} & 0.693 & 0.72 & 0.75 & 0.975 & 0.94\\
+ mouth expert & 0.64 & 0.71 & 14.8 & 2.27 & 0.100 & 25.8 & 0.856 & \textbf{0.777} & \textbf{0.74} & 0.87 & 0.978 & 0.94\\
+ reference decoder (full recipe) & \textbf{0.83} & \textbf{0.86} & \textbf{6.9} & \textbf{0.48} & \textbf{0.082} & 25.7 & 0.846 & 0.774 & \textbf{0.74} & 0.85 & \textbf{0.988} & 0.93\\
\midrule
\multicolumn{13}{l}{\emph{Anime (teacher Sync 0.446)}}\\
AE (teacher through AE) & 0.74 & 0.79 & 1.5 & 0.07 & 0.013 & 33.6 & 0.976 & 0.443 & 0.97 & 0.90 & 0.999 & 0.98\\
S1: stabilised L1 & 0.57 & 0.67 & 5.7 & 0.77 & 0.078 & \textbf{22.6} & \textbf{0.814} & 0.405 & \textbf{0.45} & 0.67 & 0.995 & 0.91\\
+ mouth expert & 0.59 & 0.77 & 5.5 & 0.62 & 0.077 & 22.5 & 0.813 & \textbf{0.602} & 0.43 & 1.02 & 0.996 & 0.91\\
+ reference decoder (full recipe) & \textbf{0.72} & \textbf{0.84} & \textbf{4.0} & \textbf{0.18} & \textbf{0.073} & 22.4 & 0.810 & 0.564 & 0.40 & 0.92 & \textbf{0.998} & 0.92\\
\midrule
\multicolumn{13}{l}{\emph{Mean over the four characters}}\\
S1 & 0.53 & 0.49 & 18.5 & 2.43 & 0.098 & \textbf{25.7} & \textbf{0.869} & 0.622 & 0.68 & 0.65 & 0.981 & 0.94\\
+ mouth expert & 0.60 & 0.72 & 16.0 & 1.82 & 0.095 & 25.6 & 0.868 & \textbf{0.744} & \textbf{0.69} & 0.87 & 0.983 & 0.94\\
full recipe & \textbf{0.87} & \textbf{0.88} & \textbf{7.6} & \textbf{0.40} & \textbf{0.075} & 25.5 & 0.859 & 0.731 & 0.69 & 0.84 & \textbf{0.990} & 0.95\\
\bottomrule\end{tabular}}\end{table*}

\subsection{Reference decoder}
The latents of a regression model are smoother than the teacher's, and the decoder of the autoencoder has never seen
such latents. We fine-tune it on the latents that the hybrid actually produces from the true history (3 steps, with
a quarter of the batches on true latents) against the true teacher frames, and condition it on the character's
still image: features of the image are injected at $1/4$, $1/2$ and full resolution through zero-initialised layers
(20\,k parameters), so that the decoder can copy skin, hair and eye detail. We call the result the \emph{reference
decoder}. The losses are pixel L1 (eyes $\times3$, mouth $\times4$), LPIPS on the frame and on the $2\times$ mouth
crop, and three adversarial terms. The discriminators are \emph{projected}: a frozen DINOv3 ViT-B/16~\cite{dinov3}
extracts tokens from layers 3, 6, 9 and 12, and small spectrally normalised convolutional heads~\cite{sn} on each
token map are trained with the hinge loss. One discriminator sees the head box ($304\times352$, weight 0.3), one
the $2\times$ mouth box and one the $2\times$ eye box (weight 0.15 each); real and fake inputs pass through DiffAugment~\cite{diffaug} (colour,
$\pm1/8$ translation). Finally, a temporal-consistency loss (weight 30) compares the change between consecutive
frames, $\lVert(\hat x_{t+1}-\hat x_t)-(x_{t+1}-x_t)\rVert_1$ with the same region weights, which suppresses
frame-to-frame shimmer of adversarially generated texture~\cite{vid2vidtemporal}. The decoder stage takes 3\,h on
one GPU. We refer to S1, the mouth expert and the reference decoder together as the \emph{full recipe}.

\subsection{Temporal-window encoder at the native frame rate}
\label{sec:window}
Two choices of an earlier version of the recipe made the student's motion uneven. First, it lowered the teacher's
25\,fps to 20\,fps, which drops every fifth frame, so that one frame step in four spans twice the time: on the Man that step carries 1.42
times the mean mouth motion in the training target itself, and the decoder amplifies it to about 1.9. Second, a
latent computed from the keyframe alone cannot say what happens between two keyframes; the decoder can only blend
from one keyframe to the next, and mouth movements faster than the latent rate are lost. Raising the weight of the
temporal loss does not help (the per-step share saturates at 1.6), because the missing motion is not in the latents.

We therefore keep the teacher's frame rate and let the encoder see a window. The decoder renders five frames per
latent interval (25\,fps at the same 5 latents per second), and the encoder receives the five frames
$5j-2,\dots,5j+2$ around keyframe $5j$, stacked along the channel axis. The window autoencoder is trained directly
on the 25\,fps frames, and every later stage works on its latents: S1, the mouth expert and the reference decoder
are trained as described above. Head tracks are estimated at 25\,fps as well. The lip-sync loss judges
windows at 20\,fps, the rate SyncNet is trained at, by decoding phases $0,1,3,4$ of each interval. The step
model has the same size and the same rate of 5 latents per second as on keyframe latents; the higher frame rate
costs only one more decoded frame per latent.

\subsection{Automatic regions}
The eye, mouth and head boxes used by the losses, the hybrid mask and stabilisation are found from the teacher
videos without landmarks: the mouth is the maximum of the temporal-difference energy in the central part of the
frame, the eyes are the strongest change in a band above it (blinks), and the head box is placed relative to both.
The same procedure is applied to photorealistic, CGI and anime characters (\cref{sec:regions}).

\section{Experiments}
\subsection{Setup}
\paragraph{Characters.} Two studio presenters (Presenter~M and Presenter~F; 7.6--7.9\,h of teacher video each,
Serbian and English) were rendered by InfiniteTalk~\cite{infinitetalk} from photographs. Four further characters
were generated for this study from still images (\cref{fig:all}): a photorealistic man and woman
(RealVisXL~\cite{realvisxl}; \emph{Man}, \emph{Woman}), a stylised 3D character (SDXL~\cite{sdxl}; \emph{CGI}) and an
anime character (Animagine XL 4~\cite{animagine}; \emph{Anime}), each with about 2\,h of Serbian and 2\,h of English
speech (the audio of the presenters), about 16\,h in total. The faces of the new characters are about $1.8\times$
larger than those of the presenters and their heads move 1.5--3$\times$ more. \Cref{tab:data} lists the data.

\paragraph{Training.} Each stage uses one NVIDIA H200 unless stated otherwise: autoencoder 6\,h and SyncNet 3\,h
(shared); per character, S1 6\,h, mouth expert 12 GPU-h (3 GPUs $\times$ 4\,h) and reference decoder 3\,h. The
presenters were trained with an earlier version of the recipe (no stabilisation; decoder fine-tuned without
reference image and discriminators), which we report separately in \cref{tab:mr}.

\paragraph{Evaluation protocol.}\label{sec:protocol} Every validation clip is generated free-running from its audio
alone, starting from the canonical latent, and moved back along the clip's own head track. Student and teacher are
therefore registered in head position, while mouth, eyes and expression are the student's own. We report, against
the teacher: PSNR, SSIM~\cite{ssim} and LPIPS (AlexNet)~\cite{lpips} on every 4th frame; FID~\cite{fid} (Inception)
on whole frames and FD$_\text{DINO}$~\cite{fddino} (DINOv3-B) on the head box, on every 5th frame pooled over all
clips of a character; \emph{Sharp$_f$} and \emph{Sharp$_m$}, the Laplacian variance of the student's head and mouth
box divided by the teacher's (median over frames; 1 = as detailed as the teacher); \emph{Keep}, Sharp$_f$ of the
last third of a clip over that of the first third (stability); \emph{Sync}, the confidence of our SyncNet (trained
on teacher data) for the student, reported next to the teacher's own value (this network also supervises the mouth expert, so \cref{sec:baselines} adds the public SyncNet); \emph{Lip-r}, the correlation of the
mouth-opening signals of student and teacher (same audio); \emph{Dyn}, mouth motion energy relative to the teacher;
\emph{Flick.}, the second temporal difference in the eye box relative to the teacher; and \emph{ID}, the cosine
similarity of DINOv3 embeddings of the head boxes. The ``AE'' rows pass the teacher's own frames through the
autoencoder and show what the representation can reach with its original, non-adversarial decoder.

\subsection{Main results}
\begin{figure*}[t]
\centering
\includegraphics[width=\textwidth]{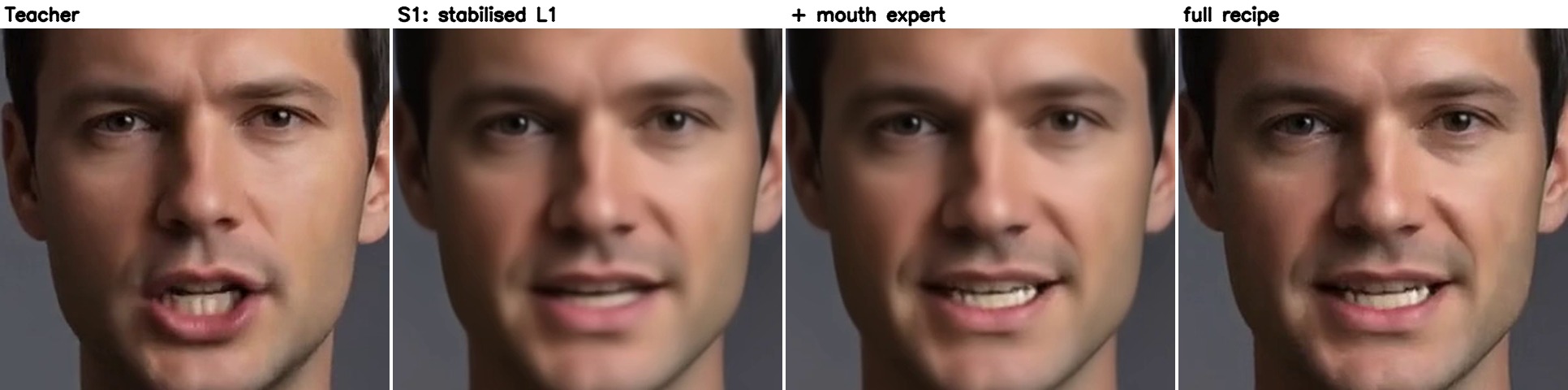}\\[2pt]
\includegraphics[width=\textwidth]{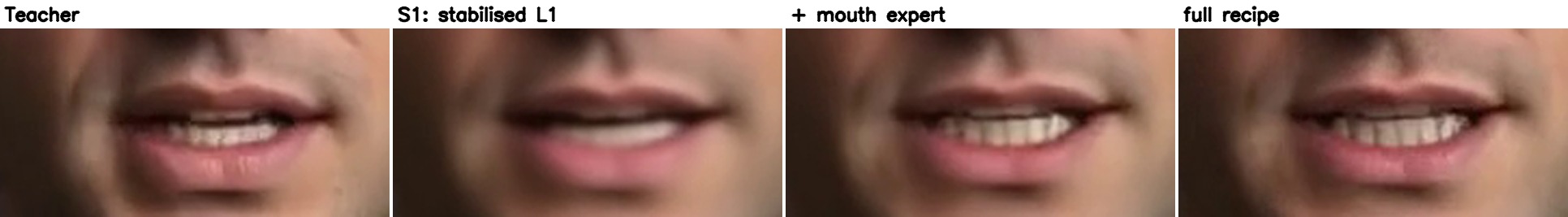}
\caption{Recipe stages on the Man (held-out clip, same moment; top: face, bottom: mouth, upscaled). Each stage adds
detail.}
\label{fig:stages}
\end{figure*}

\Cref{tab:main} reports the stages of the recipe on the four new characters. S1 is stable over clips of up to three
minutes (Keep 0.91--0.95) but soft (mean Sharp$_f$ 0.53). The mouth expert raises Sync from 0.622 to 0.744 on
average --- above the teacher's value on all four characters --- and mouth
motion (Dyn) from 0.65 to 0.87 of the teacher's, at unchanged Keep. The reference decoder then adds most of the
facial detail (Sharp$_f$ 0.60 to 0.87, Sharp$_m$ 0.72 to 0.88), lowers FID from 16.0 to 7.6 and FD$_\text{DINO}$ from
1.82 to 0.40, and raises ID to 0.990. PSNR and SSIM change by at most 0.2\,dB and 0.012 across the
stages: with mouth, eyes and expression generated freely, these pixel-aligned measures respond little to detail. The
full recipe exceeds the AE row in mouth detail on all four characters and in face detail on the Man, the Woman and CGI.
\Cref{fig:stages} shows the progression on the Man.

\begin{table*}[t]\centering\small\setlength{\tabcolsep}{6pt}
\caption{Decoder ablation on the Man (same S1; mouth expert from RR3 on). Staged rows continue from the row
above them (RR3 from RR, RRG3 from RRG, G3U/GQ3 from RRG3, D* from G3U). Weights: head / mouth discriminator.
Flick.: second temporal difference in the eye box relative to the teacher.}\label{tab:dec}
\begin{tabular}{lccccccc}\toprule
Decoder & Sharp$_f$\up & Sharp$_m$\up & FID\down & FD$_\text{DINO}$\down & LPIPS\down & Sync\up & Flick.\\\midrule
\multicolumn{8}{l}{\emph{No decoder fine-tuning}}\\
S1 (AE decoder) & 0.44 & 0.40 & 32.2 & 3.26 & 0.116 & 0.593 & 0.39\\
+ mouth expert (AE decoder) & \textbf{0.47} & \textbf{0.61} & \textbf{30.3} & \textbf{2.49} & \textbf{0.113} & \textbf{0.715} & 0.39\\
\midrule
\multicolumn{8}{l}{\emph{Decoder on L1 latents (3 h)}}\\
RR: + reference image & 0.50 & 0.42 & 16.5 & 2.52 & 0.084 & 0.619 & 0.45\\
RRG: + PatchGAN 0.1 & \textbf{0.66} & \textbf{0.45} & \textbf{13.2} & \textbf{1.69} & \textbf{0.073} & \textbf{0.629} & 0.60\\
\midrule
\multicolumn{8}{l}{\emph{Decoder on hybrid latents, staged}}\\
RR3 ($+$2.5 h) & 0.49 & 0.41 & 16.4 & 2.22 & 0.083 & 0.718 & 0.46\\
RRG3 ($+$2.5 h) & 0.64 & 0.42 & 12.3 & 1.59 & 0.073 & 0.727 & 0.62\\
G3U: PatchGAN 0.3 + mouth D ($+$3 h) & 0.70 & 0.69 & 12.3 & 1.31 & \textbf{0.072} & 0.746 & 0.71\\
GQ3: PatchGAN, R1, no SN ($+$3 h) & 0.68 & 0.56 & 11.7 & 1.10 & 0.077 & \textbf{0.750} & 1.25\\
DS1: DINOv3-S 0.1/0.05 ($+$3 h) & 0.71 & 0.76 & 8.6 & 0.57 & \textbf{0.073} & 0.744 & 0.70\\
DB1: DINOv3-B 0.1/0.05 ($+$3 h) & 0.74 & 0.76 & 8.1 & \textbf{0.45} & \textbf{0.072} & 0.742 & 0.70\\
DS3: DINOv3-S 0.3/0.15 ($+$3 h) & 0.75 & \textbf{0.77} & 7.5 & 0.48 & \textbf{0.073} & 0.741 & 0.72\\
DB3: DINOv3-B 0.3/0.15 ($+$3 h) & \textbf{0.78} & \textbf{0.77} & 6.9 & 0.46 & \textbf{0.072} & 0.734 & 0.71\\
DB3 + temporal loss ($+$2 h) & 0.76 & 0.76 & 8.0 & 0.46 & 0.074 & 0.738 & 0.64\\
MD: DINOv3 in the mouth expert, DB3 decoder & 0.76 & 0.73 & \textbf{6.7} & 0.51 & \textbf{0.073} & 0.743 & 0.71\\
\midrule
\multicolumn{8}{l}{\emph{One stage (4 h from the AE)}}\\
REC: DB3 settings & \textbf{0.76} & \textbf{0.75} & \textbf{7.4} & \textbf{0.43} & \textbf{0.075} & \textbf{0.714} & 0.68\\
\bottomrule\end{tabular}\end{table*}

\paragraph{Open-source methods.} No open-source method solves the same task: Wav2Lip~\cite{wav2lip},
MuseTalk~\cite{musetalk} and LatentSync~\cite{latentsync} repaint the mouth of an existing real video, and
Ditto~\cite{ditto} animates a still image with a general, not character-specific, model. A comparison with them is
therefore not like-for-like, and we report it in \cref{app:baselines} rather than next to the main results: it
shows what per-character distillation buys at a given inference budget, not a ranking of methods.

\subsection{Ablations}
\paragraph{Per-character models and stabilisation.} \Cref{tab:stab} compares an L1 step model trained jointly on all
four new characters with per-character models on raw and on stabilised frames (autoencoder decoder, no mouth
expert). Training one model per character gives the largest single gain: FID falls from 71.4 to 22.6 on the Man and
from 119.5 to 22.1 on Anime. Stabilisation improves the mouth on both characters (with Lanczos warps, Lip-r 0.70 to
0.74 and Dyn 0.42 to 0.52 on the Man, Lip-r 0.19 to 0.39 and Dyn 0.40 to 0.68 on Anime). On Anime, whose head moves
most (\cref{tab:data}), it also raises Sharp$_f$ from 0.30 to 0.58; on the Man, the L1 model on raw frames stays ahead
at this stage in Sharp$_f$ and FID (0.54 and 22.6 against 0.43 and 30.4).

\begin{table}[tb]\centering\small\setlength{\tabcolsep}{2.6pt}
\caption{L1 step models on raw and on stabilised frames (autoencoder decoder, no mouth expert).}\label{tab:stab}
\resizebox{\columnwidth}{!}{\begin{tabular}{lccccccc}\toprule
Model & Sharp$_f$\up & FID\down & FD$_\text{DINO}$\down & LPIPS\down & Sync\up & Lip-r\up & Dyn\\\midrule
\multicolumn{8}{l}{\emph{Man}}\\
joint L1, raw frames & 0.34 & 71.4 & 17.36 & 0.244 & 0.443 & 0.56 & 0.34\\
per-character L1, raw & \textbf{0.54} & \textbf{22.6} & 3.72 & \textbf{0.113} & 0.588 & 0.70 & 0.42\\
per-character L1, stabilised (bilinear) & 0.44 & 32.2 & \textbf{3.26} & 0.116 & 0.593 & \textbf{0.75} & 0.51\\
per-character L1, stabilised (Lanczos) & 0.43 & 30.4 & 3.65 & 0.120 & \textbf{0.597} & 0.74 & 0.52\\
\midrule
\multicolumn{8}{l}{\emph{Anime}}\\
joint L1, raw frames & 0.13 & 119.5 & 20.87 & 0.410 & 0.299 & 0.26 & 0.45\\
per-character L1, raw & 0.30 & 22.1 & 1.62 & 0.137 & 0.359 & 0.19 & 0.40\\
per-character L1, stabilised (bilinear) & 0.39 & \textbf{11.7} & \textbf{0.96} & 0.092 & \textbf{0.390} & 0.32 & 0.65\\
per-character L1, stabilised (Lanczos) & \textbf{0.58} & 22.0 & 2.21 & \textbf{0.088} & 0.328 & \textbf{0.39} & 0.68\\
\bottomrule\end{tabular}}\end{table}

\paragraph{Decoder.} \Cref{tab:dec} isolates the decoder on the Man; all rows share the same S1 and, from RR3 on,
the same mouth expert. Fine-tuning the decoder with the reference image (RR) halves FID relative to the autoencoder
decoder (32.2 to 16.5). A spectrally normalised PatchGAN at weight 0.1 (RRG) adds facial detail (Sharp$_f$ 0.50 to
0.66) but little at the mouth (Sharp$_m$ 0.42 to 0.45). Tripling its weight and adding a mouth discriminator (G3U)
raises Sharp$_m$ to 0.69 but leaves FID at 12.3; a PatchGAN with an R1 penalty~\cite{r1} instead of spectral
normalisation (GQ3) reaches Sharp$_m$ 0.56 and FID 11.7 and makes the eyes flicker (Flick.\ 1.25). The DINOv3
discriminators give the largest gain: starting from G3U, DB3 lowers FID from 12.3 to 6.9 and FD$_\text{DINO}$ from
1.31 to 0.46 and raises Sharp$_m$ to 0.77; FID improves both with the larger backbone (ViT-B against ViT-S) and with
the higher weight. A one-stage decoder (REC: the discriminators of DB3 and a temporal weight of 2, 4\,h from the autoencoder
decoder) nearly matches DB3
(FID 7.4 against 6.9, FD$_\text{DINO}$ 0.43 against 0.46, Sharp$_f$ 0.76 against 0.78), which took four consecutive
stages ($\approx$11.5\,h) with hand-chosen settings. Adding the temporal loss to DB3 lowers Flick.\ from 0.71 to 0.64
at nearly unchanged detail and Sync (FID 8.0). Adding a DINOv3 discriminator to the mouth expert (MD) changes
little: the expert decides the shape of the mouth, the decoder its rendering.

\begin{figure}[t]
\centering
\includegraphics[width=\columnwidth]{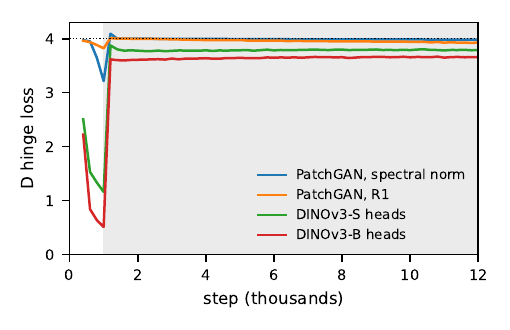}
\caption{Discriminator hinge loss during decoder fine-tuning (two discriminators; 4 = chance). Grey: generator
adversarial term switched on.}
\label{fig:dloss}
\end{figure}

\paragraph{Why PatchGAN does not help.} \Cref{fig:dloss} shows the discriminator loss during decoder fine-tuning.
With two discriminators, the hinge loss of a discriminator that cannot separate real from fake is 4. The spectrally
normalised PatchGANs stay at 3.9--4.0 for the whole run --- the same behaviour as in the GAN phase of the
autoencoder --- so their gradient carries little information. Without spectral normalisation and with R1 they
separate briefly and return to chance as soon as the generator's adversarial term is switched on. The DINOv3 heads
separate student from teacher frames within a few hundred steps (loss 0.5 for ViT-B) and stay below the PatchGAN
level once the generator responds.

\paragraph{Motion smoothness.} \Cref{tab:motion} evaluates the window encoder of \cref{sec:window} on the Man.
Motion is measured as the mean absolute difference of consecutive frames in the mouth box after a Gaussian blur
($\sigma=2.5$\,px), which removes texture noise and leaves the movement of the lips. With the decoder on true
latents, the keyframe encoder gives 0.56 of the mean motion on the first step of an interval and 1.42 on the third,
at 0.58 of the teacher's speed: the unevenness is a property of the representation, before any audio model is
involved. The window encoder brings all five steps to 0.90--1.09 and the speed to 0.93, and raises the reconstruction
PSNR on these clips from 34.5 to 42.4\,dB. Free-running from audio, the full recipe on keyframe latents at 25\,fps
still jumps into each keyframe (1.26 on step 5) and moves the mouth at 0.70 of the teacher's speed. On window
latents, S1 alone is already even (0.91--1.10) but slow (0.64), the mouth expert raises the speed to 0.84, and the
reference decoder restores detail (Sharp$_m$ 0.32 to 0.79) while leaving the five steps within 0.96--1.04, the range
of the teacher itself (0.96--1.06). The lower part of \cref{tab:motion} repeats the measurement for the full
recipe on a three-minute held-out clip of every character: the five steps stay within 0.94--1.09 on the Man, the
Woman and CGI, at 0.82--0.89 of the teacher's speed; on Anime the step into the keyframe is larger (1.39) and the
mouth moves at 0.80 of the teacher's speed.

\begin{table}[t]\centering\small\setlength{\tabcolsep}{3.2pt}
\caption{Evenness and speed of mouth motion at 25\,fps (upper two blocks: the Man). Steps 1--5: share of the mouth motion that falls
on each of the five frame steps of a latent interval (1 = even; step 5 enters the next keyframe). Speed and Fast:
mean and 95th percentile of the frame-to-frame mouth motion relative to the teacher. Top: decoder on the true
latents of two held-out clips. Middle: free-running from audio on a three-minute held-out clip (first 80\,s). Bottom: the full recipe on a whole
three-minute held-out clip of each character (the teacher's five steps lie within 0.96--1.03 on all four);
Sharp$_m$ here is the median over frames.}
\label{tab:motion}
\resizebox{\columnwidth}{!}{\begin{tabular}{lcccccccc}\toprule
 & 1 & 2 & 3 & 4 & 5 & Speed\up & Fast\up & Sharp$_m$\up\\\midrule
Teacher & 0.98 & 1.06 & 1.04 & 0.96 & 0.97 & 1 & 1 & 1\\
\multicolumn{9}{l}{\emph{Decoder on true latents}}\\
Keyframe encoder & 0.56 & 1.08 & 1.42 & 1.06 & 0.89 & 0.58 & 0.56 & --\\
Window encoder & 0.97 & 0.99 & 1.09 & 0.90 & 1.03 & 0.93 & 0.89 & --\\\midrule
\multicolumn{9}{l}{\emph{Free-running from audio}}\\
Keyframe enc., full recipe & 0.84 & 0.96 & 0.98 & 0.97 & 1.26 & 0.70 & 0.66 & 0.77\\
Window enc., S1 & 0.96 & 0.96 & 1.10 & 1.08 & 0.91 & 0.64 & 0.59 & 0.32\\
\quad + mouth expert & 0.99 & 0.95 & 1.15 & 0.97 & 0.94 & 0.84 & 0.76 & 0.55\\
\quad + reference decoder & 1.02 & 0.98 & 1.01 & 0.96 & 1.04 & 0.82 & 0.77 & 0.79\\
\midrule
\multicolumn{9}{l}{\emph{Full recipe, free-running, per character}}\\
Man & 1.01 & 0.95 & 1.01 & 0.98 & 1.05 & 0.82 & 0.78 & 0.81\\
Woman & 1.00 & 0.96 & 0.96 & 1.00 & 1.09 & 0.84 & 0.79 & 0.78\\
CGI & 1.05 & 0.94 & 0.96 & 1.00 & 1.04 & 0.89 & 0.87 & 0.78\\
Anime & 0.93 & 0.88 & 0.80 & 1.00 & 1.39 & 0.80 & 0.68 & 0.81\\
\bottomrule\end{tabular}}\end{table}

\paragraph{Step-model backbone.} \Cref{tab:backbone} replaces the U-Net by the transformer of \cref{sec:step}
on the Man and leaves the rest of the recipe untouched: the mouth expert is initialised from the transformer and the
reference decoder is fine-tuned on its rollouts with the same settings. Trained from scratch for 8\,h each, the
two step models reach almost the same free-running validation error (0.445 for the transformer, 0.449 for the U-Net).
With the full recipe the transformer synchronises above the teacher (0.769 against 0.746), keeps the face as sharp
as the teacher (1.00) and the identity (0.984 against 0.985); the U-Net keeps more detail in the mouth (Sharp$_m$
0.96 against 0.83) and a lower FID (9.5 against 20.7) and is 0.8\,ms faster per step, so it remains our default.
The mouth expert and the decoder needed no change to work with the transformer.

\begin{table}[t]\centering\small\setlength{\tabcolsep}{3pt}
\caption{Step-model backbone on the Man (25\,fps, teacher Sync 0.746): the U-Net against a transformer of the same
size, with everything else in the recipe unchanged. \emph{Step only}: both trained from scratch for 8\,h and decoded
with the autoencoder decoder. \emph{Full recipe}: with mouth expert and reference decoder; the transformer step model
is the one trained from scratch. Time is one step in PyTorch (bfloat16) on an H200.}
\label{tab:backbone}
\resizebox{\columnwidth}{!}{%
\begin{tabular}{lcccccccccc}\toprule
Backbone & Params & ms & Sync\up & Lip-r\up & Dyn & Sharp$_f$ & Sharp$_m$ & FID\down & FD$_\text{DINO}$\down & ID\up\\\midrule
\multicolumn{11}{l}{\emph{Step only}}\\
U-Net & 6.6\,M & 3.6 & 0.722 & 0.76 & 0.61 & 0.51 & 0.38 & 28.8 & 3.09 & 0.973\\
Transformer & 6.5\,M & 4.4 & 0.704 & 0.78 & 0.57 & 0.47 & 0.37 & 46.3 & 3.19 & 0.973\\\midrule
\multicolumn{11}{l}{\emph{Full recipe}}\\
U-Net & 6.6\,M & 3.6 & 0.788 & 0.81 & 0.80 & 0.99 & 0.96 & 9.5 & 0.60 & 0.985\\
Transformer & 6.5\,M & 4.4 & 0.769 & 0.79 & 0.71 & 1.00 & 0.83 & 20.7 & 0.96 & 0.984\\
\bottomrule\end{tabular}}\end{table}

\paragraph{Interpolation of the head warps.}
\label{sec:interp}
\Cref{tab:interp} measures how much detail (Laplacian variance relative to the original frame) survives aligning a
teacher frame and moving it back. Bilinear interpolation keeps 0.63 after one warp and 0.48 after the round trip,
bicubic 0.86 and Lanczos 0.93 after the round trip, with a round-trip PSNR of 42.8, 50.3 and 53.4\,dB. Since every
training frame is warped once and every output frame once more, the recipe uses Lanczos for both warps. Retraining
the per-character stages on Lanczos-aligned frames raises Sharp$_f$ of the full recipe on all four characters (for
example from 0.64 to 0.98 on the Woman); FID improves on the Woman and CGI and is somewhat higher on the Man and Anime.
\Cref{tab:main} reports models trained on Lanczos-aligned frames. The lower block of \cref{tab:interp} is a separate check of the two warps: there the full recipe was trained on bilinearly and on Lanczos-aligned frames with the keyframe encoder at 20\,fps (\cref{sec:window}), so its numbers are not those of \cref{tab:main}. The ablations in \cref{tab:stab,tab:dec} use bilinearly aligned frames.

\begin{table}[t]\centering\small\setlength{\tabcolsep}{4pt}
\caption{Interpolation of the stabilisation warps, measured on 324 teacher frames of the four new characters with
their real head tracks: detail kept after aligning, after aligning and moving back, and PSNR of the round trip.}
\label{tab:interp}
\begin{tabular}{lccc}\toprule
Interpolation & Aligned & Round trip & PSNR (dB)\\\midrule
bilinear & 0.63 & 0.48 & 42.8\\
bicubic & 0.89 & 0.86 & 50.3\\
Lanczos & 0.95 & 0.93 & 53.4\\\midrule\multicolumn{4}{l}{\emph{Full recipe (20\,fps) on bilinear $\rightarrow$ Lanczos aligned frames}}\\
& Sharp$_f$\up & FID\down & FD$_\text{DINO}$\down\\
Man & 0.76 $\rightarrow$ 0.91 & 7.4 $\rightarrow$ 8.7 & 0.43 $\rightarrow$ 0.68\\
Woman & 0.64 $\rightarrow$ 0.98 & 10.1 $\rightarrow$ 5.9 & 0.30 $\rightarrow$ 0.33\\
CGI & 0.66 $\rightarrow$ 0.88 & 9.1 $\rightarrow$ 6.4 & 0.47 $\rightarrow$ 0.43\\
Anime & 0.47 $\rightarrow$ 0.82 & 5.6 $\rightarrow$ 8.1 & 0.20 $\rightarrow$ 0.48\\
\bottomrule\end{tabular}\end{table}

\paragraph{Automatic regions.}
\label{sec:regions}
\Cref{tab:regions} compares the automatically found boxes with hand-placed boxes. The head box, which masks the
alignment and frames the head discriminator, agrees best (IoU 0.83--0.96); the smaller mouth and eye boxes reach a
mean IoU of 0.65 and 0.66. The models reported in this paper used the hand-placed boxes; the automatic boxes were
exercised in an end-to-end run of the pipeline.

\begin{table}[t]\centering\small
\caption{Automatic regions: intersection over union with hand-placed boxes (boxes of $10\times19$, $12\times28$ and
$38\times44$ latent cells; one cell = 8\,px).}\label{tab:regions}
\begin{tabular}{lccc}\toprule
Character & Mouth & Eyes & Head\\\midrule
Man & 0.67 & 0.74 & 0.83\\
Woman & 0.81 & 0.67 & 0.83\\
CGI & 0.74 & 0.67 & 0.96\\
Anime & 0.37 & 0.57 & 0.91\\
\midrule Mean & 0.65 & 0.66 & 0.88\\
\bottomrule\end{tabular}\end{table}

\subsection{Studio presenters}
\Cref{tab:mr} reports the two presenters, trained with the earlier version of the recipe and evaluated with the
same protocol. On these smaller faces an L1 step model on raw frames already keeps much of the facial detail
(Sharp$_f$ 0.77 and 0.80). The mouth expert raises Sync above the teacher's value (0.759 and 0.741 against 0.706 and
0.705) and Sharp$_m$ from 0.50 to 0.84 and from 0.48 to 0.75. The earlier decoder, fine-tuned on hybrid latents
without reference image and discriminators, lowers FID further (9.5 to 7.8 and 9.4 to 8.3) and raises Sync, but
reduces detail (Sharp$_f$ 0.81 to 0.65 and 0.67). The reference decoder of the full recipe removes this trade-off:
on the new characters it raises detail and lowers FID at the same time (\cref{tab:main}).

\begin{table*}[t]\centering\small\setlength{\tabcolsep}{3.2pt}
\caption{Studio presenters (earlier recipe: raw frames, decoder fine-tuned with L1/LPIPS only), same protocol and
columns as \cref{tab:main}.}\label{tab:mr}
\resizebox{\textwidth}{!}{\begin{tabular}{lcccccccccccc}\toprule
Model & Sharp$_f$\up & Sharp$_m$\up & FID\down & FD$_\text{DINO}$\down & LPIPS\down & PSNR\up & SSIM\up & Sync\up & Lip-r\up & Dyn & ID\up & Keep\\\midrule
\multicolumn{13}{l}{\emph{Presenter M (teacher Sync 0.706)}}\\
AE & 0.98 & 0.95 & 0.8 & 0.08 & 0.002 & 43.2 & 0.990 & 0.626 & 0.88 & 0.74 & 0.998 & 0.95\\
L1 & 0.77 & 0.50 & 11.0 & 0.97 & 0.024 & 27.8 & 0.949 & 0.674 & 0.40 & 0.55 & 0.992 & 0.89\\
+ mouth expert & \textbf{0.81} & \textbf{0.84} & 9.5 & 0.79 & 0.024 & 27.7 & 0.948 & 0.759 & 0.40 & 0.70 & \textbf{0.992} & 0.89\\
+ decoder on hybrid latents & 0.65 & 0.60 & \textbf{7.8} & \textbf{0.78} & \textbf{0.023} & \textbf{27.9} & \textbf{0.950} & \textbf{0.782} & \textbf{0.44} & 0.68 & \textbf{0.993} & 0.90\\
\midrule
\multicolumn{13}{l}{\emph{Presenter F (teacher Sync 0.705)}}\\
AE & 0.96 & 0.91 & 0.6 & 0.05 & 0.003 & 41.3 & 0.987 & 0.608 & 0.88 & 0.69 & 0.998 & 0.96\\
L1 & 0.80 & 0.48 & 10.4 & 0.87 & 0.035 & 26.0 & \textbf{0.923} & 0.653 & 0.37 & 0.51 & 0.992 & 0.99\\
+ mouth expert & \textbf{0.81} & \textbf{0.75} & 9.4 & 0.72 & 0.035 & 25.9 & 0.923 & 0.741 & 0.37 & 0.69 & \textbf{0.993} & 0.98\\
+ decoder on hybrid latents & 0.67 & 0.58 & \textbf{8.3} & \textbf{0.69} & \textbf{0.033} & \textbf{26.1} & \textbf{0.924} & \textbf{0.769} & \textbf{0.41} & 0.69 & \textbf{0.993} & 0.98\\
\bottomrule\end{tabular}}\end{table*}

\subsection{Speed and deployment}
\Cref{tab:speed} lists model sizes and speed. Generation is causal with a fixed 0.6\,s audio look-ahead. Compiled
with TensorRT (step model and mouth expert INT8, decoder and audio encoder FP16), one latent takes
3.5--3.9\,ms on an H200 (measured with four frames per latent; the 25\,fps decoder renders five); an RTX A6000 sustains 44 and an H200 56 simultaneous real-time streams. The teacher needed
about 7.5 H200-seconds per second of video for the renders used here.

\begin{table}[t]\centering\small\setlength{\tabcolsep}{3pt}
\caption{Size and speed. RTF: generation time / audio duration (lower is faster).}\label{tab:speed}
\begin{tabular}{lr}\toprule
Component & Parameters\\\midrule
Whisper-tiny encoder (audio) & 7.7\,M\\
Step model (S1) & 6.6\,M\\
Mouth expert & 6.6\,M\\
Decoder (+ reference branch) & 0.62\,M + 0.02\,M\\
\midrule
\multicolumn{2}{l}{\emph{Speed}}\\
PyTorch, H200, batch 1, RTF & 0.074\\
TensorRT, H200, per latent (4 frames) & 3.5--3.9\,ms\\
Real-time streams, RTX A6000 / H200 & 44 / 56\\
Teacher (InfiniteTalk), H200, RTF & $\approx$7.5\\
\bottomrule\end{tabular}\end{table}

\section{Conclusion}
A diffusion talking-head model can be distilled into a small, real-time, autoregressive avatar of one character with
a recipe that does not change from character to character. The main steps were to train one student per character on
head-stabilised frames with detail-preserving warps, to separate the stable rollout from the expressive mouth, and to
let a decoder that knows the character's appearance be judged by frozen self-supervised features. Motion becomes as
even as the teacher's once the latents are computed from a window of frames at the teacher's own frame rate. The pipeline runs
end to end, from teacher renders to a deployable model, without manual steps.

\section*{Author contributions}
A.P. and E.S. conceived the study. A.P. developed the method, implemented it and wrote the paper. M.M. produced the
teacher videos with InfiniteTalk. A.P., V.T. and A.A. carried out the experiments.

{\small
\bibliographystyle{abbrvnat}
\bibliography{references}
}

\appendix
\newtcolorbox{algobox}[1]{colback=white,colframe=black!60,boxrule=0.5pt,arc=1pt,left=4pt,right=4pt,top=2pt,bottom=2pt,
  fonttitle=\bfseries\small,title={#1},breakable}
\newcommand{\kw}[1]{\textbf{#1}}
\newcommand{\cm}[1]{\hfill{\color{black!55}\textit{#1}}}

\begin{table*}[t]\centering\small
\caption{Hyper-parameters of the recipe (identical for every character).}\label{tab:hyper}
\resizebox{\textwidth}{!}{\begin{tabular}{lll}\toprule
Stage & Setting & Value\\\midrule
Data & frames / latent grid / keyframes & $416\times720$, 25 fps / $16\times90\times52$ / every 5th frame (encoder window 5 frames)\\
Autoencoder & time, batch, lr, losses & 6 h, 16, $3\cdot10^{-4}$, L1 + 0.5 LPIPS + $10^{-4}$ KL\\
Audio & encoder, window, look-ahead, tokens & Whisper-tiny, 2 s, 0.6 s, $40\times384$\\
SyncNet & video / audio window, time & 5 frames (250 ms) / 450 ms, 3 h, batch 64, lr $3\cdot10^{-4}$\\
Step model (S1) & widths, history, params & 96/144/192, 8 latents (1.6 s), 6.6 M\\
 & time, batch, lr & 6 h, 32, $3\cdot10^{-4}$ (1k warm-up, cosine to 5\,\%)\\
 & unroll, history noise, mouth weight & 4, 0.05, $\times4$; best of 30-s free-running validation (every 20 min)\\
 & transformer variant & patch 4 ($23\times13$ tokens), 2 temporal + 8 spatial blocks, width 96 / 192, 4 heads, 6.5 M\\
Stabilisation & ECC & Euclidean, half resolution, 40 it., $\epsilon=10^{-4}$, head-box mask, init.\ from previous frame\\
 & rejection, smoothing, warps & 60 px / 0.25 rad, Gaussian $\sigma=1.5$ frames, Lanczos (both directions)\\
Mouth expert (M) & init, noise, unroll & from S1, 64-d AR(1) ($\rho=0.9$), 3 steps through the frozen decoder\\
 & time, batch, lr & 3 GPUs $\times$ 4 h, 8 per GPU, $4\cdot10^{-5}$ (cosine to 10\,\%)\\
 & losses & latent L1 + 0.5 pixel L1 (eyes $\times3$, mouth $\times6$) + LPIPS + LPIPS$_{2\times\text{mouth}}$ + 0.1 sync\\
 & discriminators & PatchGAN frame 0.05, eyes 0.05, mouth 0.05 (half res.); 1k-step D warm-up\\
Hybrid & mask & mouth box +2 cells, box filter 5 cells (feathered)\\
Reference decoder (D) & init, reference branch & AE decoder (0.62 M) + still-image branch (20 k, zero-init) at $1/4$, $1/2$, 1\\
 & time, batch, lr, unroll & 3 h, 8, $5\cdot10^{-5}$ (cosine to 10\,\%), 3 steps, 25\,\% true latents\\
 & reconstruction & L1 (eyes $\times3$, mouth $\times4$) + LPIPS + LPIPS$_{2\times\text{mouth}}$\\
 & discriminators & DINOv3 ViT-B/16 frozen, layers 3/6/9/12, heads $1{\times}1$-$3{\times}3$-$1{\times}1$ (256, SN), hinge\\
 & & head box $304\times352$: 0.3; $2\times$ mouth box: 0.15; $2\times$ eye box: 0.15; D lr $2\cdot10^{-4}$, from step 200; G from step 1000\\
 & augmentation & DiffAugment: brightness $\pm0.1$, saturation and contrast $\times[0.75,1.25]$, translation $\pm1/8$\\
 & temporal loss & weight 30, consecutive frames, same region weights\\
\bottomrule\end{tabular}}\end{table*}

\section{Algorithms}
\label{app:algo}
Algorithm~1 is the complete training recipe as run by \texttt{scripts/pipeline.sh}; Algorithms~2--5
detail head stabilisation, the automatic regions, one training step of the reference decoder and live inference.
\Cref{tab:hyper} lists all hyper-parameters; they are the same for every character.

\begin{algobox}{Algorithm 1: Training recipe (one data set of characters $\mathcal{C}$)}
\small
\kw{Input:} teacher clips $\{(V_i, a_i, c_i, \ell_i)\}$ (video, 16\,kHz audio, character, language)\\
\kw{Output:} per character $c$: step model $S_c$, mouth expert $M_c$, decoder $D_c$, head tracks $\mathcal{T}_c$
\begin{enumerate}[leftmargin=1.6em,itemsep=0pt,topsep=2pt,label=\arabic*:]
\item Keep every $V_i$ at 25\,fps, $416\times720$; hold out every 25th clip per (character, language). \cm{prep}
\item Find eye, mouth and head boxes of every $c$ (Algorithm~3). \cm{regions}
\item Train the window autoencoder $(E, D^{0})$ on frames of all characters, $w_j=(x_{5j-2},\dots,x_{5j+2})$: $\hat x_{5j+p}=D^0(E(w_j),E(w_{j+1}),p)$,
      loss $\lVert\hat x-x\rVert_1+0.5\,\mathrm{LPIPS}+10^{-4}\mathrm{KL}$. \cm{ae, 6 h}
\item Whisper-tiny features $f_j\in\mathbb{R}^{40\times384}$ of every latent $j$ (window $[0.2j-1.4, 0.2j+0.6]$\,s, last 40 frames). \cm{audio}
\item Train SyncNet on teacher mouth crops (5 frames) vs.\ audio (450\,ms), contrastive. \cm{syncnet, 3 h}
\item \kw{for} $c\in\mathcal{C}$: estimate head tracks $\mathcal{T}_c$ and aligned clips $\tilde V_i$ (Algorithm~2). \cm{stab}
\item Latents $z^{(i)}_j=E(\tilde w^{(i)}_{j})$; per-channel statistics; canonical latent $\bar z_c$ = mean of first latents of $c$. \cm{latents}
\item \kw{for} $c\in\mathcal{C}$ \kw{(in parallel)}:
  \begin{enumerate}[leftmargin=1.4em,itemsep=0pt,topsep=0pt,label=\alph*:]
  \item \kw{S1.} Train $S_c$ (U-Net, or a transformer of the same size): history $h=z_{j-8:j}$ (+ $\mathcal{N}(0,0.05^2)$), unroll 4 own predictions
        $\hat z_{j+k}=\hat z_{j+k-1}+S_c(h,f_{j+k},c)$, loss $\sum_k\lVert(\hat z_{j+k}-z_{j+k})\odot w\rVert_1$ (mouth rows $\times4$);
        keep the checkpoint with the lowest 30\,s free-running validation error. \cm{6 h}
  \item \kw{M.} $M_c\leftarrow S_c$ + AR(1) noise input; unroll 3 steps, decode with frozen $D^0$, loss: latent L1 + 0.5 pixel L1
        (mouth $\times6$) + LPIPS (frame, $2\times$ mouth) + 0.1 SyncNet + 0.05 PatchGAN (frame, eyes, mouth). \cm{12 GPU-h}
  \item \kw{D.} $D_c\leftarrow D^0$ + reference branch ($\mathrm{ref}_c$ = still image); train with Algorithm~4. \cm{3 h}
  \end{enumerate}
\item Render and evaluate every validation clip (\cref{sec:protocol}). \cm{eval}
\end{enumerate}
\end{algobox}

\begin{figure*}[t]\centering
\includegraphics[width=0.48\textwidth]{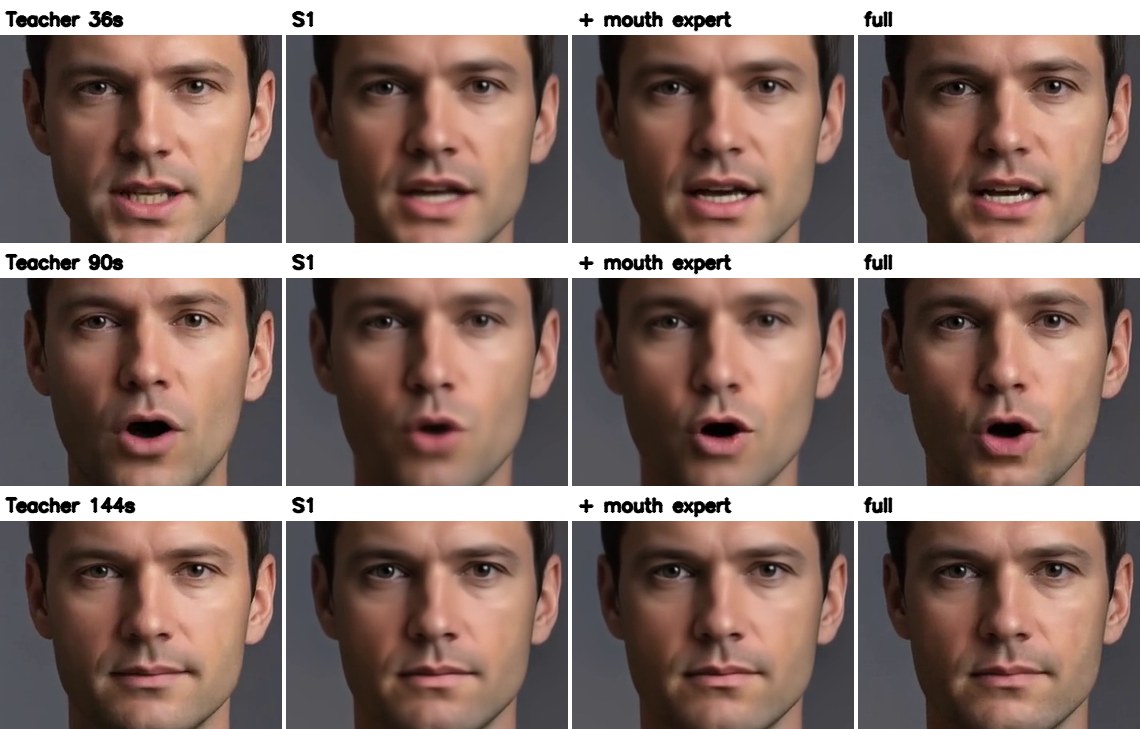}\hfill
\includegraphics[width=0.48\textwidth]{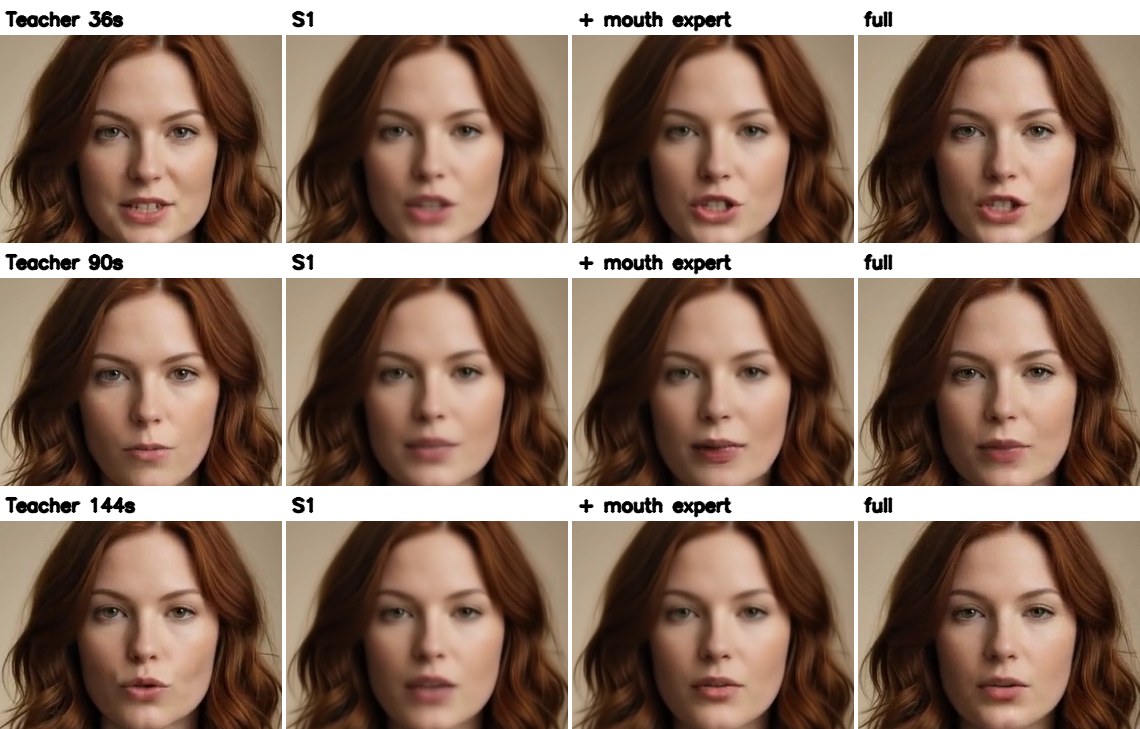}
\caption{Recipe stages on the Man (left) and the Woman (right) at 20\,\%, 50\,\% and 80\,\% of a held-out English
clip. Columns: teacher, S1, + mouth expert, full recipe.}
\label{fig:app-stages-man}
\end{figure*}
\begin{figure*}[t]\centering
\includegraphics[width=0.48\textwidth]{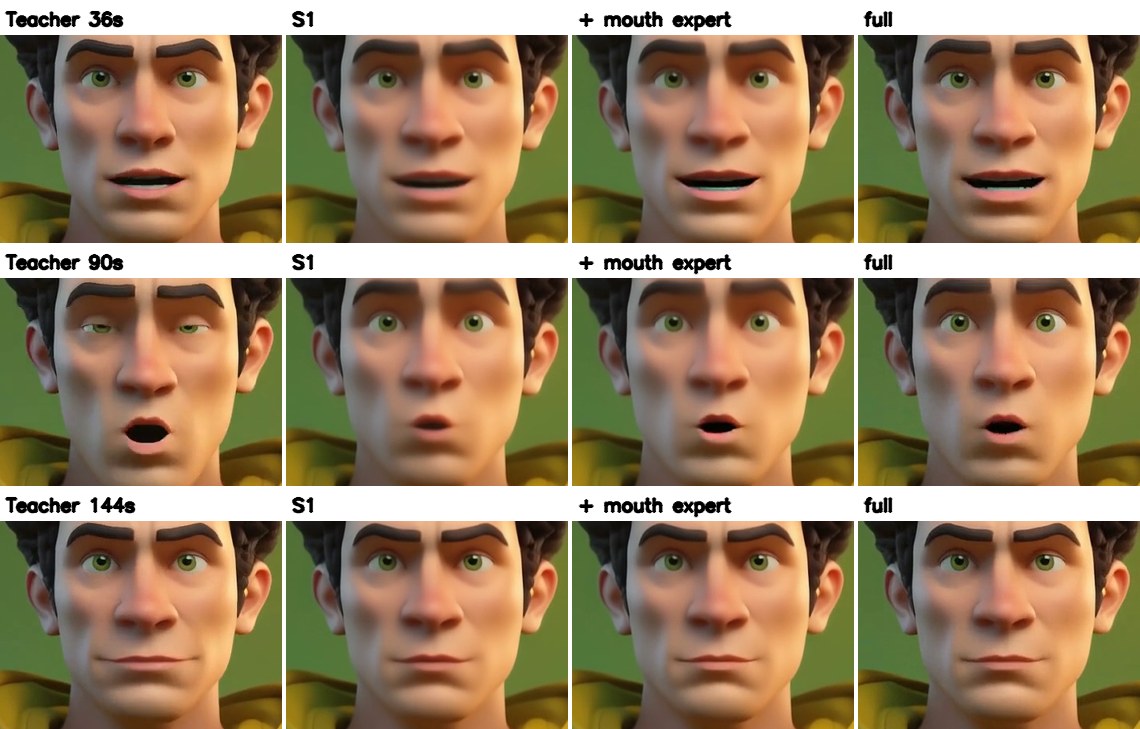}\hfill
\includegraphics[width=0.48\textwidth]{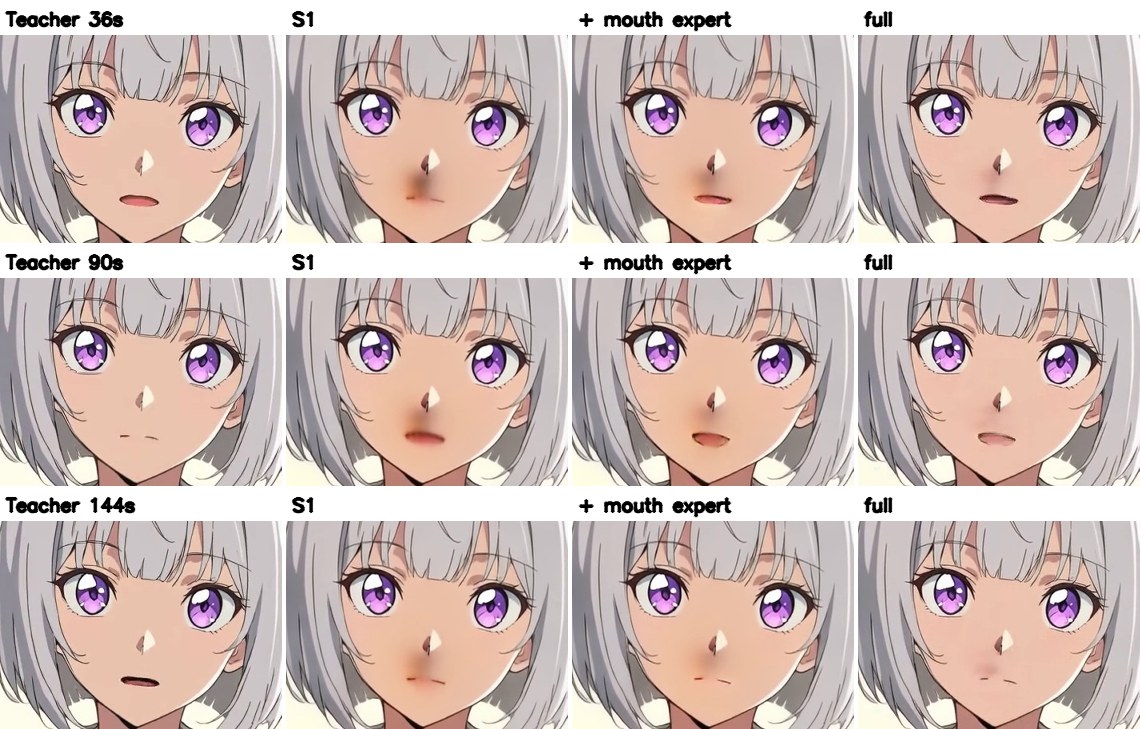}
\caption{Recipe stages on CGI (left) and Anime (right), as in \cref{fig:app-stages-man}.}
\label{fig:app-stages-cgi}
\end{figure*}

\begin{algobox}{Algorithm 2: Head stabilisation of one clip}
\small
\kw{Input:} frames $x_1..x_n$ of character $c$; reference $r_c$ = mean of the first frames of 24 training clips of $c$; head box $H_c$\\
\kw{Output:} track $W_1..W_n$ (Euclidean $2\times3$), aligned frames $\tilde x_1..\tilde x_n$
\begin{enumerate}[leftmargin=1.6em,itemsep=0pt,topsep=2pt,label=\arabic*:]
\item $W\leftarrow I$; template $g_r$ = Gaussian-blurred ($\sigma{=}1$) grey $r_c$ at half resolution.
\item \kw{for} $t=1..n$: $W'\leftarrow\mathrm{ECC}_\text{Euclidean}(g_r, \mathrm{grey}_{1/2}(x_t);\ \text{init }W,\ \text{mask }H_c,\ 40\text{ it.})$;
      accept $W'$ if $|$translation$|<60$\,px (half resolution) and $|\theta|<0.25$\,rad (else keep $W$); store $(t_x, t_y, \theta)_t$ at full resolution.
\item Smooth $(t_x,t_y,\theta)$ over time with a Gaussian ($\sigma=1.5$ frames); $W_t\leftarrow$ transform of the smoothed parameters.
\item $\tilde x_t\leftarrow\mathrm{warp}^{-1}(x_t, W_t)$ with Lanczos interpolation, border replicated.
\end{enumerate}
\kw{Inference:} the student's frame $y_t$ is shown as $\mathrm{warp}(y_t, W_{t\bmod n'})$ along any track of $c$ (Lanczos).
\end{algobox}

\begin{algobox}{Algorithm 3: Automatic regions of character $c$}
\small
\begin{enumerate}[leftmargin=1.6em,itemsep=0pt,topsep=2pt,label=\arabic*:]
\item $E\leftarrow$ mean over $\le$400 frames of 24 training clips of $|g_t-g_{t-2}|$ (grey), Gaussian-smoothed ($\sigma=6$\,px).
\item Mouth centre $(m_y,m_x)\leftarrow\arg\max E$ in the central region (rows 25--80\,\%, columns 25--75\,\%).
\item Eye row $e_y\leftarrow\arg\max_y\max_x E$ in the band 60--230\,px above $m_y$; $e_x$ = centre of the columns above half of that row's maximum.
\item Boxes of fixed size (latent cells): mouth $10\times19$ and loss box $8\times15$ at $(m_y,m_x)$; eyes $12\times28$ at $(e_y,e_x)$;
      head $38\times44$ ending 4 cells below the mouth box; hybrid mask = mouth box grown by 2 cells (4 below).
\end{enumerate}
\end{algobox}

\begin{algobox}{Algorithm 4: One training step of the reference decoder $D_c$}
\small
\kw{Given:} frozen $S_c, M_c$; trainable $D_c$ (with $\mathrm{ref}_c$); frozen DINOv3-B $\phi$; trainable heads $\{h^{\text{head}}_l\},\{h^{\text{mouth}}_l\},\{h^{\text{eyes}}_l\}$, $l\in\{3,6,9,12\}$
\begin{enumerate}[leftmargin=1.6em,itemsep=0pt,topsep=2pt,label=\arabic*:]
\item Sample a window: true latents $z_{j-8..j+3}$, features $f_{j..j+2}$, phases $p_k\in\{0..4\}$, teacher frames $x_k$ and $x_k^{+}$ (next frame).
\item With prob.\ 0.25 use the true latents; else roll out the hybrid from the true history:
      $\hat z_{k}=S_c(h)$, drawn latent $\check z_k=\hat z_k + m_c\odot(M_c(h)-\hat z_k)$, $h\leftarrow[h_{2:}, \hat z_k]$.
\item $y_k=D_c(\check z_{k-1},\check z_k,p_k;\mathrm{ref}_c)$; $y_k^{+}$ = the decoded next frame (next phase or next latent pair).
\item $\mathcal{L}_\text{rec}=\lVert(y-x)\odot w\rVert_1+\mathrm{LPIPS}(y,x)+\mathrm{LPIPS}(\uparrow_2\!\mathrm{mouth}(y),\uparrow_2\!\mathrm{mouth}(x))$ \quad ($w$: eyes 3, mouth 4)
\item $\mathcal{L}_\text{temp}=\lVert((y^{+}-y)-(x^{+}-x))\odot w\rVert_1$
\item $d^{\text{head}}(u)=\big[h^{\text{head}}_l(\phi_l(\mathrm{aug}(u)))\big]_l$ on the head box, $d^{\text{mouth}}$ and $d^{\text{eyes}}$ likewise on the $2\times$ mouth and eye boxes.
\item Generator (after 1000 steps): $\mathcal{L}_G=\mathcal{L}_\text{rec}+30\,\mathcal{L}_\text{temp}-0.3\,\overline{d^{\text{head}}(y)}-0.15\,\overline{d^{\text{mouth}}(y)}-0.15\,\overline{d^{\text{eyes}}(y)}$; Adam step on $D_c$.
\item Discriminator heads (after 200 steps): hinge $\sum_{d}\overline{\max(0,1-d(x))}+\overline{\max(0,1+d(\mathrm{sg}(y)))}$; Adam step on the heads.
\end{enumerate}
\end{algobox}

\begin{algobox}{Algorithm 5: Live inference}
\small
\kw{Input:} audio stream; character $c$; track $\mathcal{T}_c$. \kw{State:} history $h\leftarrow[\bar z_c]^8$, expert noise $\epsilon\leftarrow\mathcal{N}(0,I)$
\begin{enumerate}[leftmargin=1.6em,itemsep=0pt,topsep=2pt,label=\arabic*:]
\item \kw{every 200\,ms} (latent $j$, once audio up to $0.2j+0.6$\,s is available):
\item \quad $f_j\leftarrow$ Whisper-tiny on the last 2\,s; $\hat z_j\leftarrow S_c(h,f_j,c)$; $\epsilon\leftarrow0.9\epsilon+0.436\,\mathcal{N}(0,I)$
\item \quad $\check z_j\leftarrow\hat z_j+m_c\odot(M_c(h,f_j,c,\epsilon)-\hat z_j)$; $h\leftarrow[h_{2:},\hat z_j]$ \cm{expert never enters $h$}
\item \quad output frames $\mathrm{warp}\big(D_c(\check z_{j-1},\check z_j,p;\mathrm{ref}_c), W_{5(j-1)+p}\big)$, $p=0..4$
\end{enumerate}
\end{algobox}

\begin{figure*}[t]\centering
\includegraphics[width=0.24\textwidth]{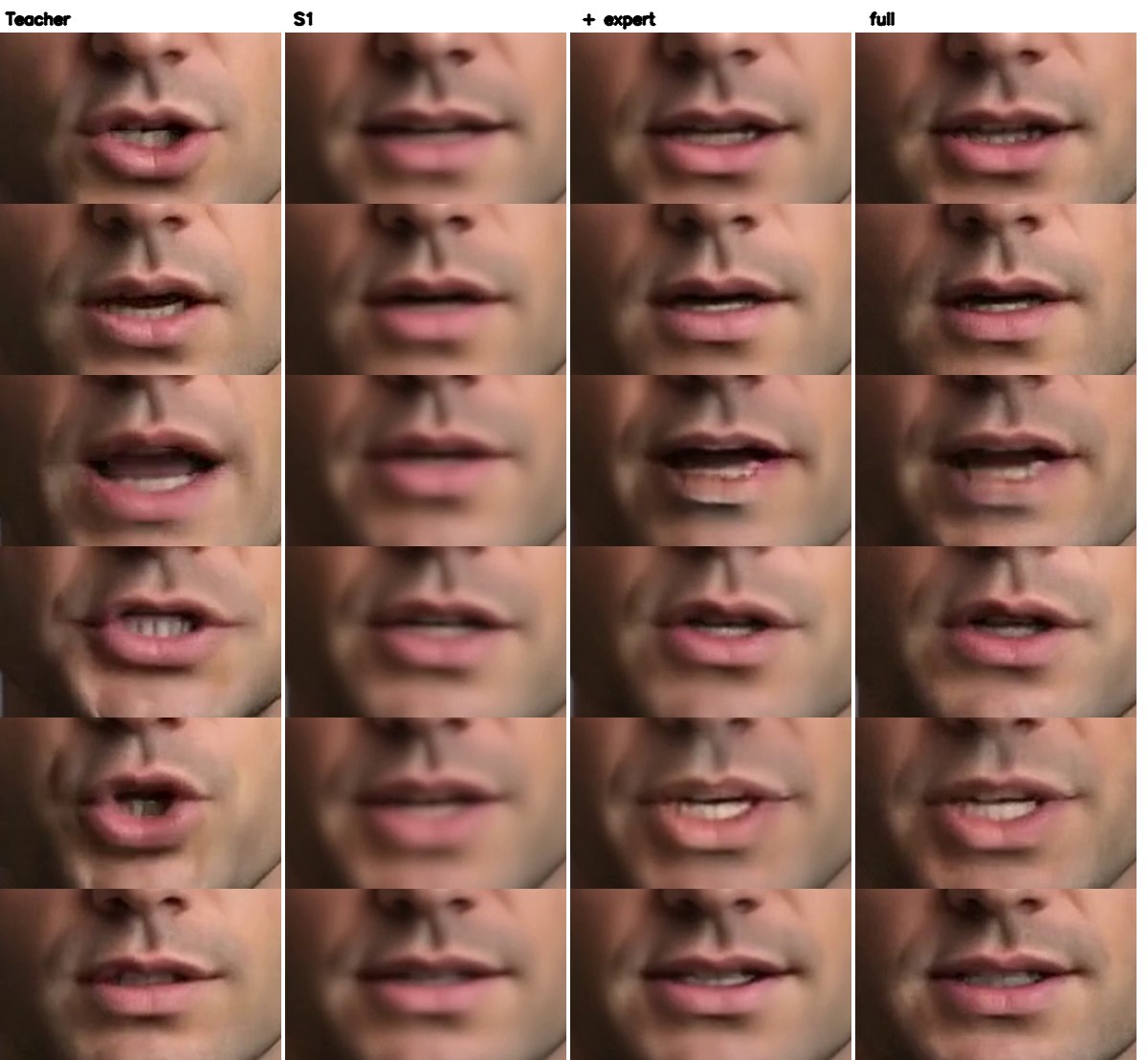}\hfill
\includegraphics[width=0.24\textwidth]{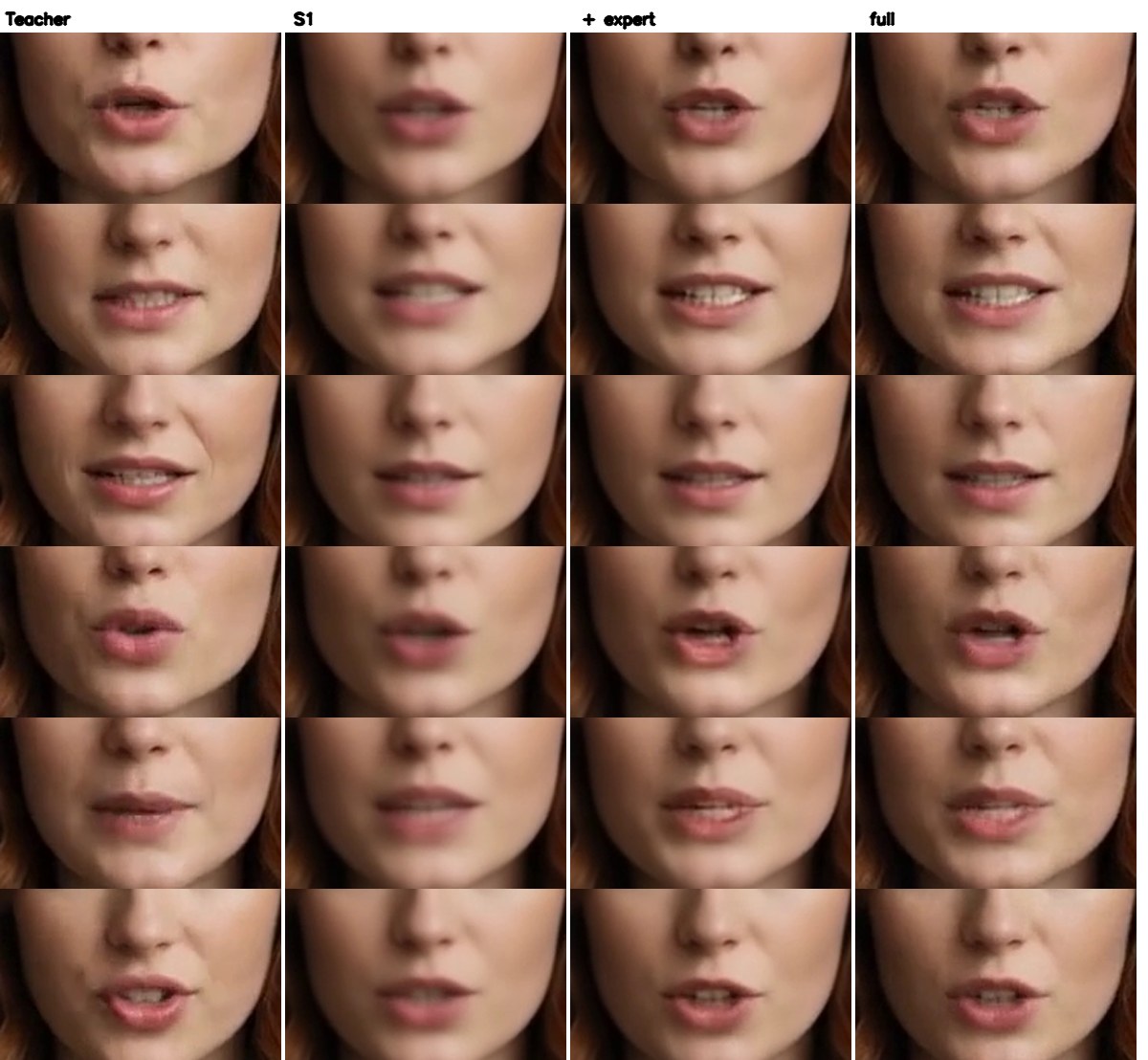}\hfill
\includegraphics[width=0.24\textwidth]{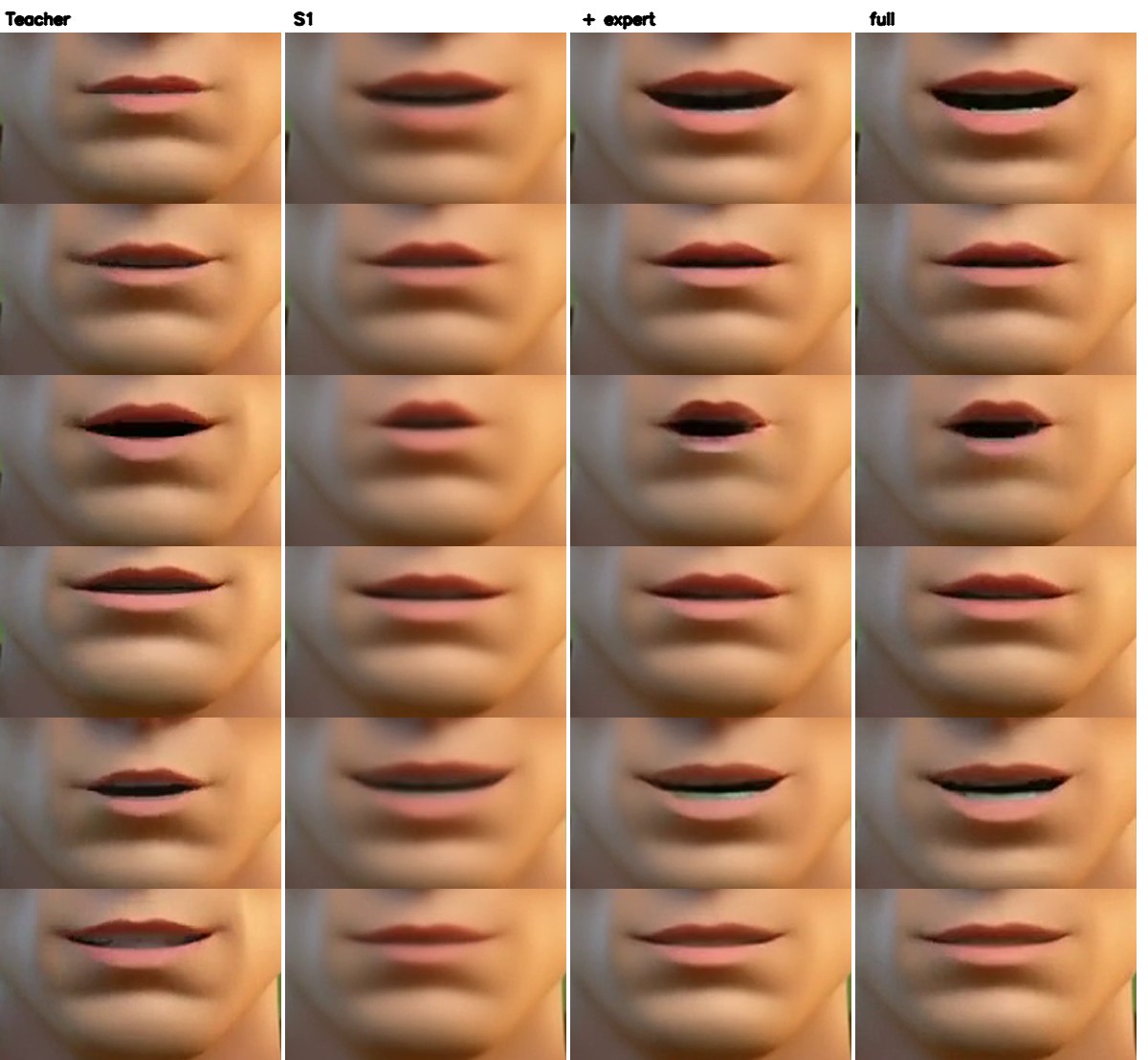}\hfill
\includegraphics[width=0.24\textwidth]{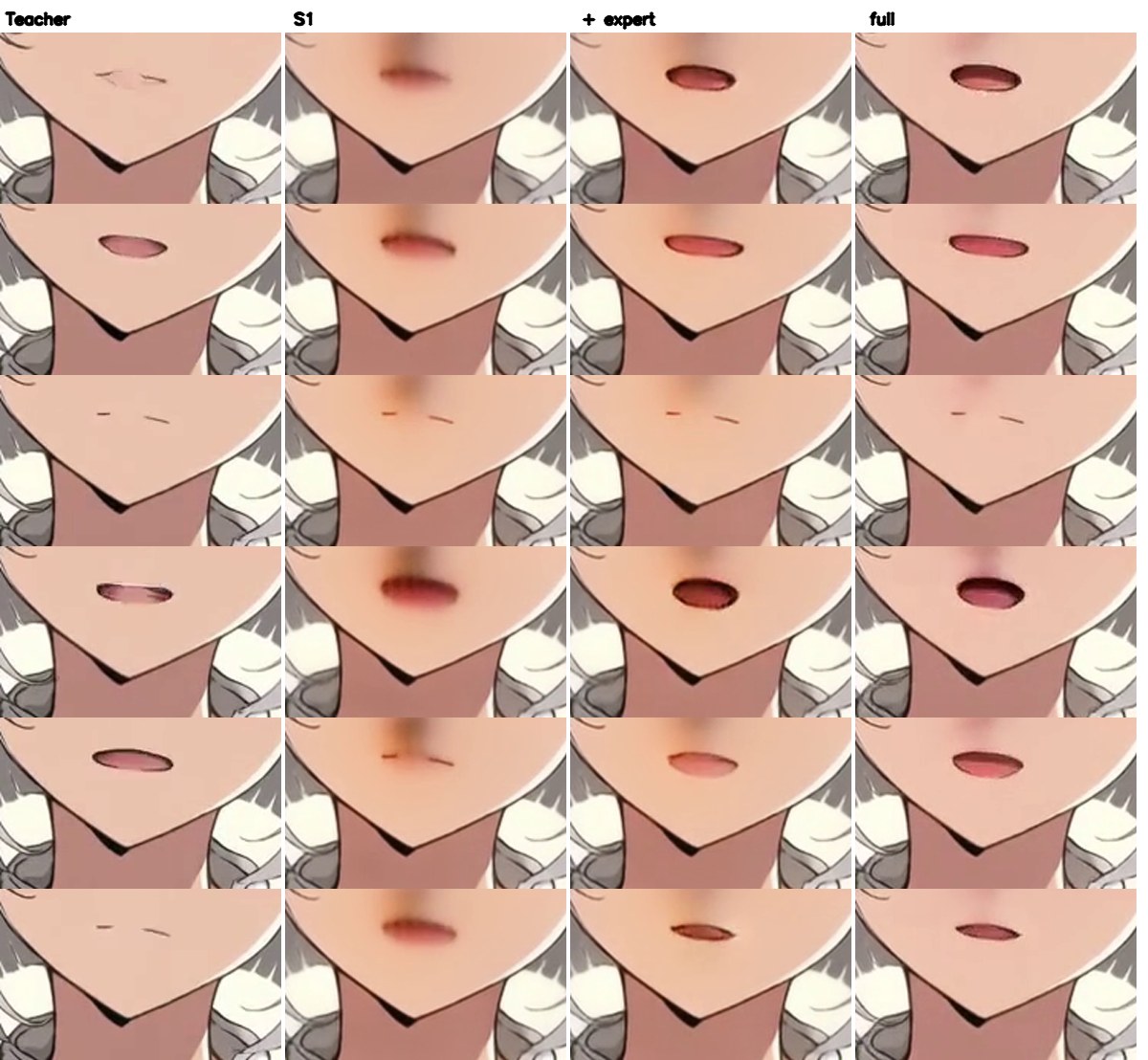}
\caption{Mouth region at six moments of a held-out clip (rows) for the Man, the Woman, CGI and Anime (left to
right). Columns in each panel: teacher, S1, + mouth expert, full recipe.}
\label{fig:app-mouths}
\end{figure*}
\begin{figure*}[t]\centering
\includegraphics[width=0.49\textwidth]{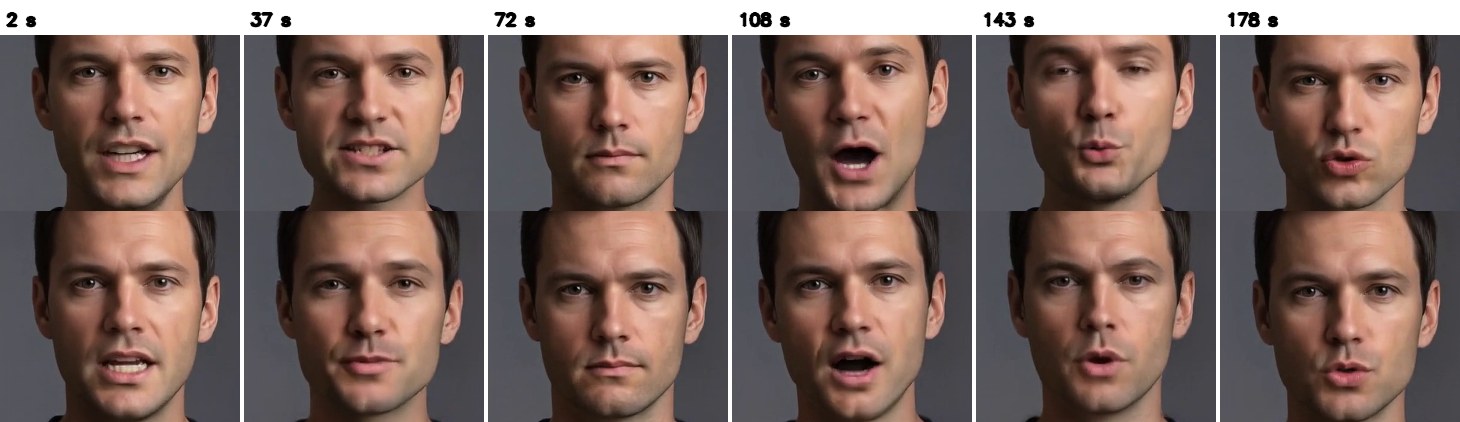}\hfill
\includegraphics[width=0.49\textwidth]{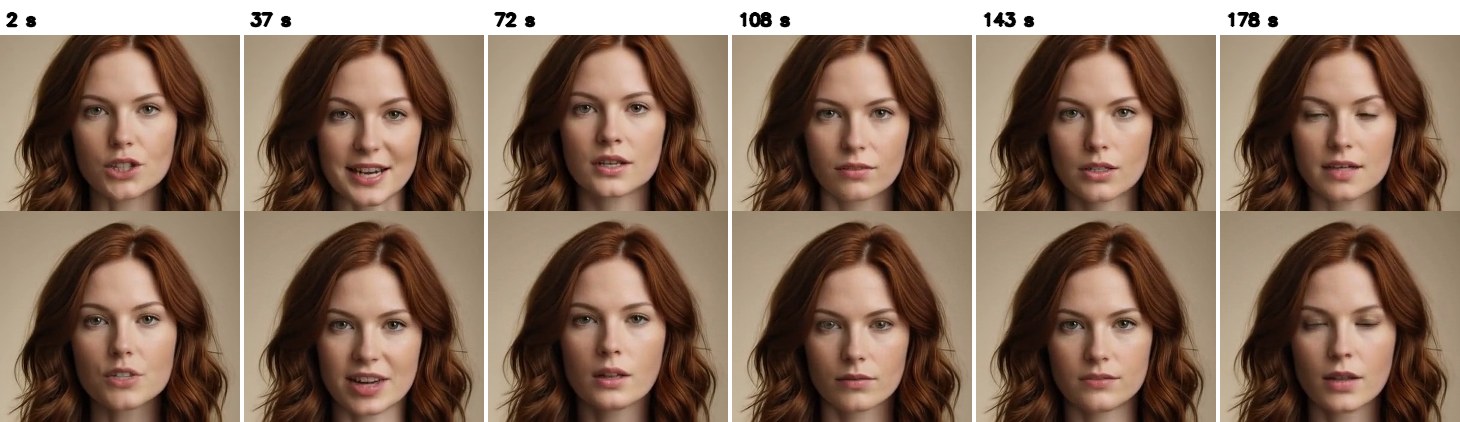}\\[4pt]
\includegraphics[width=0.49\textwidth]{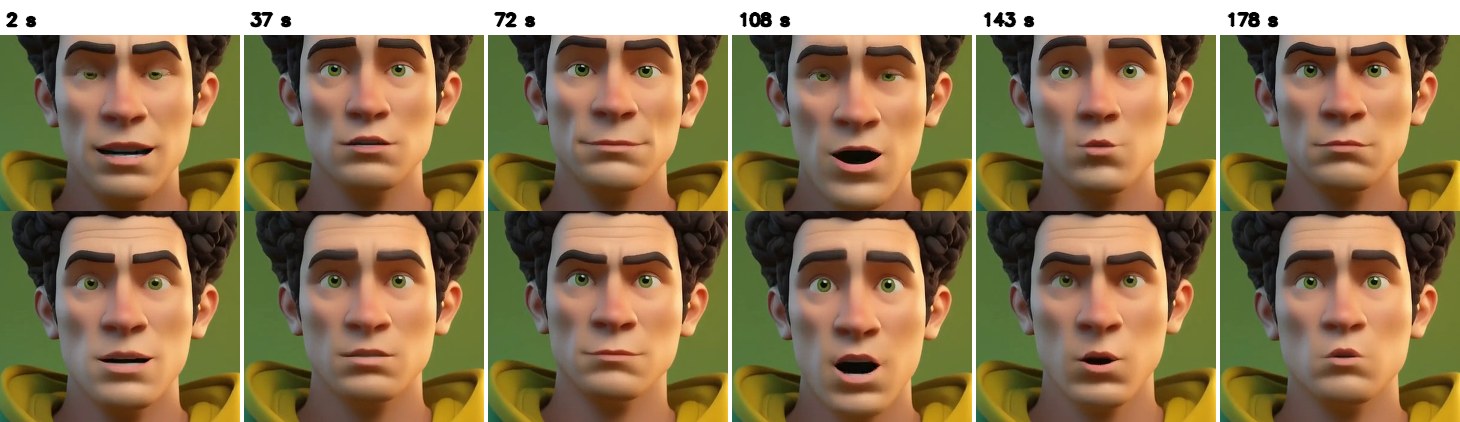}\hfill
\includegraphics[width=0.49\textwidth]{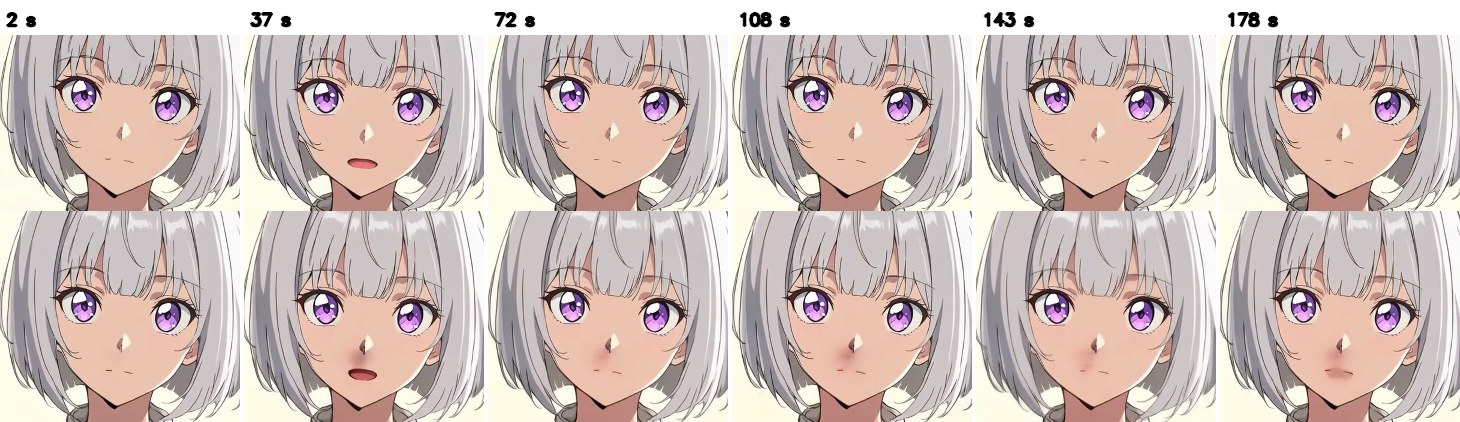}
\caption{Full recipe over whole held-out clips (about three minutes): teacher (top row of each panel) and student
(bottom row) at six evenly spaced moments. The student generates the clip from the audio alone, starting from the
canonical latent.}
\label{fig:app-strips}
\end{figure*}

\begin{figure*}[tp]\centering
\begin{minipage}[t]{0.64\textwidth}\centering
\includegraphics[width=0.235\textwidth]{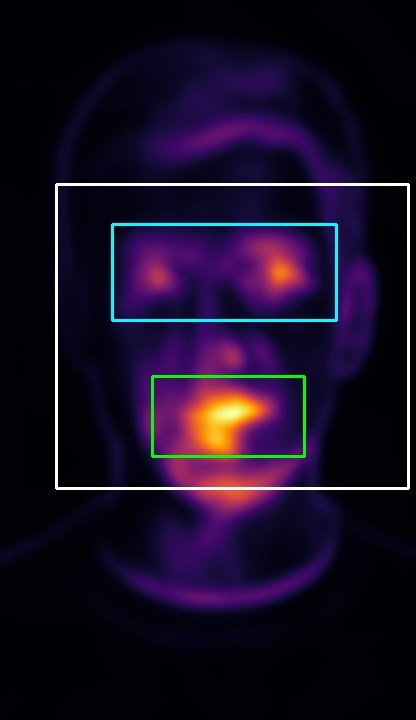}\hfill
\includegraphics[width=0.235\textwidth]{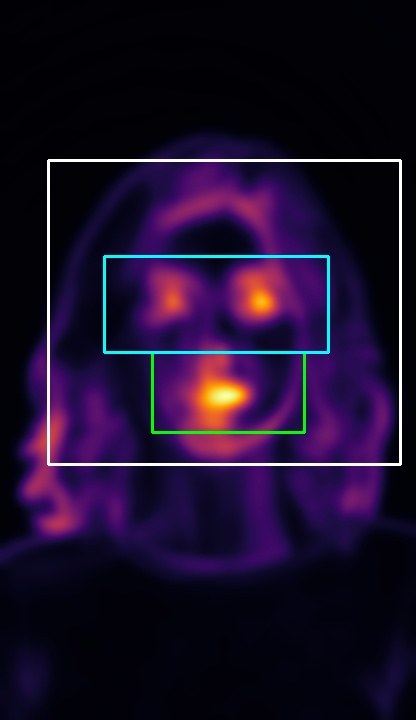}\hfill
\includegraphics[width=0.235\textwidth]{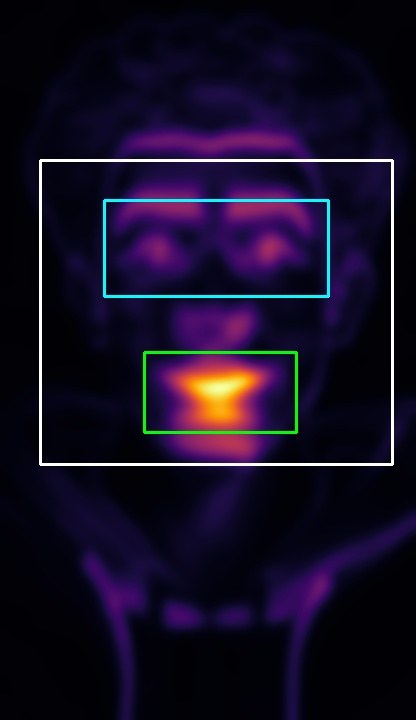}\hfill
\includegraphics[width=0.235\textwidth]{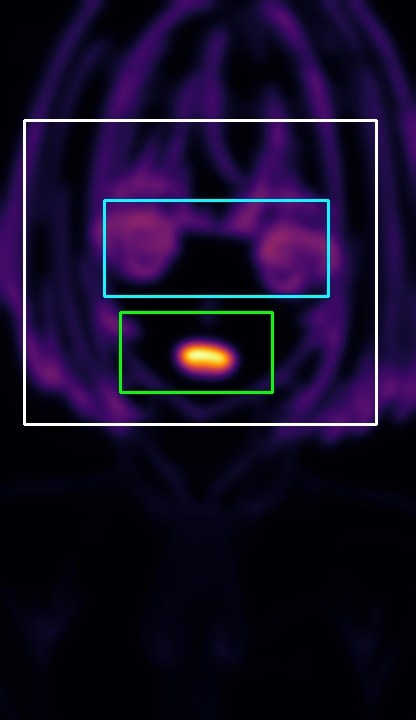}
\caption{Temporal-difference energy of the teacher videos and the automatically found mouth (green), eye (cyan)
and head (white) boxes for the Man, the Woman, CGI and Anime.}
\label{fig:app-regions}
\end{minipage}\hfill
\begin{minipage}[t]{0.33\textwidth}\centering
\includegraphics[width=\textwidth]{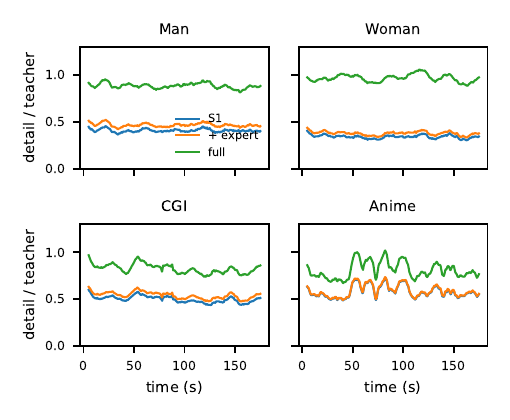}
\caption{Detail of the head box relative to the teacher over a held-out clip (moving average over 10\,s).}
\label{fig:app-sharp}
\end{minipage}
\end{figure*}

\section{Further quantitative comparisons}
\label{app:quant}
\Cref{tab:lang} splits the results by language. The stages order in the same way in Serbian and in English, and the
student's Sync follows the teacher's in each language. \Cref{tab:spread} gives the spread over clips: the gain of
the mouth expert in Sync exceeds three standard deviations on every character, and the gain of the reference
decoder in Sharp$_f$ exceeds three standard deviations on the Man and the Woman, two on CGI and one on Anime.
\Cref{fig:app-sharp} plots the detail of the head box over time for the three stages.

\begin{table*}[tp]\centering\small\setlength{\tabcolsep}{4pt}
\caption{Results per language (all validation clips of each character and language). Sync$_T$: the teacher's
own SyncNet confidence on the same clips. The presenters use the earlier recipe of \cref{tab:mr}.}\label{tab:lang}
\begin{tabular}{lcccccccccc}\toprule
Model & Sharp$_f$\up & Sharp$_m$\up & LPIPS\down & SSIM\up & Sync\up & Sync$_T$ & Lip-r\up & Dyn & Flick. & ID\up\\\midrule
\multicolumn{11}{l}{\emph{Man, Serbian (3 clips, 3.9 min)}}\\
S1 & 0.50 & 0.36 & 0.118 & \textbf{0.906} & 0.696 & 0.741 & 0.82 & 0.57 & 0.43 & 0.968\\
+ mouth expert & 0.62 & 0.62 & 0.111 & 0.904 & \textbf{0.789} & 0.741 & \textbf{0.83} & 0.77 & 0.65 & 0.973\\
full recipe & \textbf{1.00} & \textbf{0.96} & \textbf{0.084} & 0.893 & 0.783 & 0.741 & \textbf{0.83} & 0.79 & 0.65 & \textbf{0.983}\\
\midrule
\multicolumn{11}{l}{\emph{Man, English (4 clips, 5.5 min)}}\\
S1 & 0.53 & 0.41 & 0.103 & \textbf{0.917} & 0.712 & 0.750 & 0.78 & 0.58 & 0.47 & 0.972\\
+ mouth expert & 0.64 & 0.64 & 0.098 & 0.915 & \textbf{0.799} & 0.750 & \textbf{0.80} & 0.79 & 0.67 & 0.977\\
full recipe & \textbf{0.98} & \textbf{0.97} & \textbf{0.071} & 0.905 & 0.792 & 0.750 & \textbf{0.80} & 0.81 & 0.68 & \textbf{0.986}\\
\midrule
\multicolumn{11}{l}{\emph{Woman, Serbian (5 clips, 1.9 min)}}\\
S1 & 0.46 & 0.53 & 0.107 & \textbf{0.892} & 0.676 & 0.766 & 0.85 & 0.60 & 0.52 & 0.980\\
+ mouth expert & 0.57 & 0.80 & 0.103 & 0.891 & \textbf{0.789} & 0.766 & \textbf{0.87} & 0.79 & 0.70 & 0.982\\
full recipe & \textbf{0.95} & \textbf{0.88} & \textbf{0.073} & 0.880 & 0.783 & 0.766 & \textbf{0.87} & 0.78 & 0.68 & \textbf{0.991}\\
\midrule
\multicolumn{11}{l}{\emph{Woman, English (5 clips, 6.9 min)}}\\
S1 & 0.47 & 0.51 & 0.101 & \textbf{0.893} & 0.690 & 0.764 & 0.75 & 0.61 & 0.53 & 0.981\\
+ mouth expert & 0.56 & 0.76 & 0.097 & 0.891 & \textbf{0.806} & 0.764 & \textbf{0.78} & 0.82 & 0.73 & 0.984\\
full recipe & \textbf{0.91} & \textbf{0.84} & \textbf{0.068} & 0.882 & 0.800 & 0.764 & \textbf{0.78} & 0.80 & 0.70 & \textbf{0.992}\\
\midrule
\multicolumn{11}{l}{\emph{CGI, Serbian (3 clips, 3.9 min)}}\\
S1 & 0.55 & 0.37 & 0.105 & \textbf{0.855} & 0.697 & 0.696 & 0.71 & 0.75 & 0.54 & 0.975\\
+ mouth expert & 0.63 & 0.68 & 0.102 & 0.854 & \textbf{0.782} & 0.696 & \textbf{0.72} & 0.87 & 0.71 & 0.978\\
full recipe & \textbf{0.82} & \textbf{0.85} & \textbf{0.084} & 0.844 & 0.778 & 0.696 & \textbf{0.72} & 0.85 & 0.75 & \textbf{0.987}\\
\midrule
\multicolumn{11}{l}{\emph{CGI, English (4 clips, 5.5 min)}}\\
S1 & 0.57 & 0.42 & 0.101 & \textbf{0.858} & 0.690 & 0.710 & 0.73 & 0.76 & 0.55 & 0.976\\
+ mouth expert & 0.64 & 0.72 & 0.098 & 0.857 & \textbf{0.774} & 0.710 & \textbf{0.75} & 0.88 & 0.72 & 0.978\\
full recipe & \textbf{0.84} & \textbf{0.87} & \textbf{0.081} & 0.847 & 0.771 & 0.710 & \textbf{0.75} & 0.86 & 0.76 & \textbf{0.988}\\
\midrule
\multicolumn{11}{l}{\emph{Anime, Serbian (5 clips, 3.9 min)}}\\
S1 & 0.54 & 0.67 & 0.082 & \textbf{0.806} & 0.430 & 0.468 & \textbf{0.43} & 0.68 & 0.50 & 0.995\\
+ mouth expert & 0.56 & 0.78 & 0.081 & 0.805 & \textbf{0.610} & 0.468 & \textbf{0.43} & 1.00 & 0.58 & 0.996\\
full recipe & \textbf{0.70} & \textbf{0.84} & \textbf{0.077} & 0.803 & 0.578 & 0.468 & 0.40 & 0.93 & 0.60 & \textbf{0.998}\\
\midrule
\multicolumn{11}{l}{\emph{Anime, English (5 clips, 6.9 min)}}\\
S1 & 0.58 & 0.67 & 0.075 & \textbf{0.819} & 0.391 & 0.433 & \textbf{0.46} & 0.66 & 0.53 & 0.995\\
+ mouth expert & 0.60 & 0.76 & 0.074 & 0.818 & \textbf{0.598} & 0.433 & 0.43 & 1.03 & 0.62 & 0.996\\
full recipe & \textbf{0.73} & \textbf{0.83} & \textbf{0.071} & 0.815 & 0.557 & 0.433 & 0.40 & 0.92 & 0.63 & \textbf{0.998}\\
\midrule
\multicolumn{11}{l}{\emph{Presenter M, Serbian (8 clips, 12.7 min)}}\\
L1 & 0.76 & 0.50 & 0.025 & 0.948 & 0.672 & 0.707 & 0.37 & 0.56 & 0.65 & 0.991\\
+ mouth expert & \textbf{0.80} & \textbf{0.84} & 0.025 & 0.947 & 0.757 & 0.707 & 0.37 & 0.71 & 0.67 & \textbf{0.992}\\
+ decoder on hybrid latents & 0.64 & 0.60 & \textbf{0.024} & \textbf{0.948} & \textbf{0.779} & 0.707 & \textbf{0.41} & 0.69 & 0.64 & \textbf{0.992}\\
\midrule
\multicolumn{11}{l}{\emph{Presenter M, English (7 clips, 8.7 min)}}\\
L1 & 0.79 & 0.50 & 0.022 & 0.951 & 0.677 & 0.706 & 0.43 & 0.53 & 0.63 & 0.992\\
+ mouth expert & \textbf{0.83} & \textbf{0.84} & 0.022 & 0.950 & 0.761 & 0.706 & 0.44 & 0.68 & 0.65 & \textbf{0.993}\\
+ decoder on hybrid latents & 0.66 & 0.60 & \textbf{0.021} & \textbf{0.952} & \textbf{0.785} & 0.706 & \textbf{0.49} & 0.67 & 0.62 & \textbf{0.993}\\
\midrule
\multicolumn{11}{l}{\emph{Presenter F, Serbian (9 clips, 11.7 min)}}\\
L1 & 0.82 & 0.49 & 0.041 & \textbf{0.920} & 0.649 & 0.705 & 0.31 & 0.51 & 0.56 & 0.992\\
+ mouth expert & \textbf{0.84} & \textbf{0.78} & 0.041 & 0.920 & 0.731 & 0.705 & 0.33 & 0.69 & 0.59 & \textbf{0.992}\\
+ decoder on hybrid latents & 0.70 & 0.60 & \textbf{0.040} & \textbf{0.921} & \textbf{0.757} & 0.705 & \textbf{0.35} & 0.68 & 0.58 & \textbf{0.993}\\
\midrule
\multicolumn{11}{l}{\emph{Presenter F, English (9 clips, 8.7 min)}}\\
L1 & 0.76 & 0.46 & 0.026 & \textbf{0.927} & 0.659 & 0.704 & 0.44 & 0.52 & 0.50 & 0.993\\
+ mouth expert & \textbf{0.77} & \textbf{0.71} & 0.026 & 0.927 & 0.755 & 0.704 & 0.43 & 0.70 & 0.52 & \textbf{0.993}\\
+ decoder on hybrid latents & 0.64 & 0.55 & \textbf{0.025} & \textbf{0.928} & \textbf{0.784} & 0.704 & \textbf{0.48} & 0.71 & 0.52 & \textbf{0.994}\\
\bottomrule\end{tabular}\end{table*}

\begin{table*}[tp]\centering\small\setlength{\tabcolsep}{4pt}
\caption{Mean $\pm$ standard deviation over validation clips (unweighted).}\label{tab:spread}
\begin{tabular}{llcccccc}\toprule
Character & Model & Clips & Sharp$_f$ & Sharp$_m$ & LPIPS & Sync & Lip-r\\\midrule
Man & S1 & 7 & 0.542 $\pm$ 0.036 & 0.375 $\pm$ 0.028 & 0.106 $\pm$ 0.008 & 0.698 $\pm$ 0.018 & 0.800 $\pm$ 0.049\\
Man & + mouth expert & 7 & 0.658 $\pm$ 0.034 & 0.615 $\pm$ 0.031 & 0.101 $\pm$ 0.007 & 0.781 $\pm$ 0.022 & 0.818 $\pm$ 0.042\\
Man & full recipe & 7 & 1.010 $\pm$ 0.029 & 0.920 $\pm$ 0.050 & 0.076 $\pm$ 0.006 & 0.774 $\pm$ 0.022 & 0.821 $\pm$ 0.041\\
\midrule
Woman & S1 & 10 & 0.494 $\pm$ 0.038 & 0.521 $\pm$ 0.017 & 0.098 $\pm$ 0.008 & 0.683 $\pm$ 0.020 & 0.806 $\pm$ 0.057\\
Woman & + mouth expert & 10 & 0.592 $\pm$ 0.035 & 0.768 $\pm$ 0.030 & 0.095 $\pm$ 0.008 & 0.790 $\pm$ 0.017 & 0.821 $\pm$ 0.054\\
Woman & full recipe & 10 & 0.959 $\pm$ 0.046 & 0.853 $\pm$ 0.031 & 0.067 $\pm$ 0.007 & 0.783 $\pm$ 0.017 & 0.824 $\pm$ 0.055\\
\midrule
CGI & S1 & 7 & 0.601 $\pm$ 0.056 & 0.388 $\pm$ 0.043 & 0.094 $\pm$ 0.013 & 0.694 $\pm$ 0.016 & 0.740 $\pm$ 0.050\\
CGI & + mouth expert & 7 & 0.682 $\pm$ 0.059 & 0.677 $\pm$ 0.055 & 0.091 $\pm$ 0.013 & 0.772 $\pm$ 0.017 & 0.762 $\pm$ 0.043\\
CGI & full recipe & 7 & 0.891 $\pm$ 0.074 & 0.829 $\pm$ 0.067 & 0.076 $\pm$ 0.010 & 0.768 $\pm$ 0.015 & 0.759 $\pm$ 0.043\\
\midrule
Anime & S1 & 10 & 0.606 $\pm$ 0.078 & 0.703 $\pm$ 0.074 & 0.079 $\pm$ 0.025 & 0.435 $\pm$ 0.038 & 0.545 $\pm$ 0.206\\
Anime & + mouth expert & 10 & 0.623 $\pm$ 0.077 & 0.805 $\pm$ 0.078 & 0.078 $\pm$ 0.026 & 0.617 $\pm$ 0.027 & 0.511 $\pm$ 0.197\\
Anime & full recipe & 10 & 0.765 $\pm$ 0.085 & 0.875 $\pm$ 0.088 & 0.075 $\pm$ 0.026 & 0.583 $\pm$ 0.029 & 0.467 $\pm$ 0.206\\
\bottomrule\end{tabular}\end{table*}

\section{Comparison with open-source methods}
\label{app:baselines}\label{sec:baselines}
This comparison is in the appendix because the methods do not solve the same task as our student, so their numbers
are not directly comparable with \cref{tab:main}: (i) the dubbing methods need a real video of the character as
input and copy everything but the mouth from it, which favours them on whole-frame measures; (ii) all four are
general models, while our student is trained per character on teacher renders; (iii) their output does not follow the
teacher's head track, so the frame-by-frame measures of our protocol do not apply; and (iv) three of the four cannot
process one of our four characters at all. We report it for context.

\begin{figure*}[tp]\centering
\includegraphics[width=\textwidth]{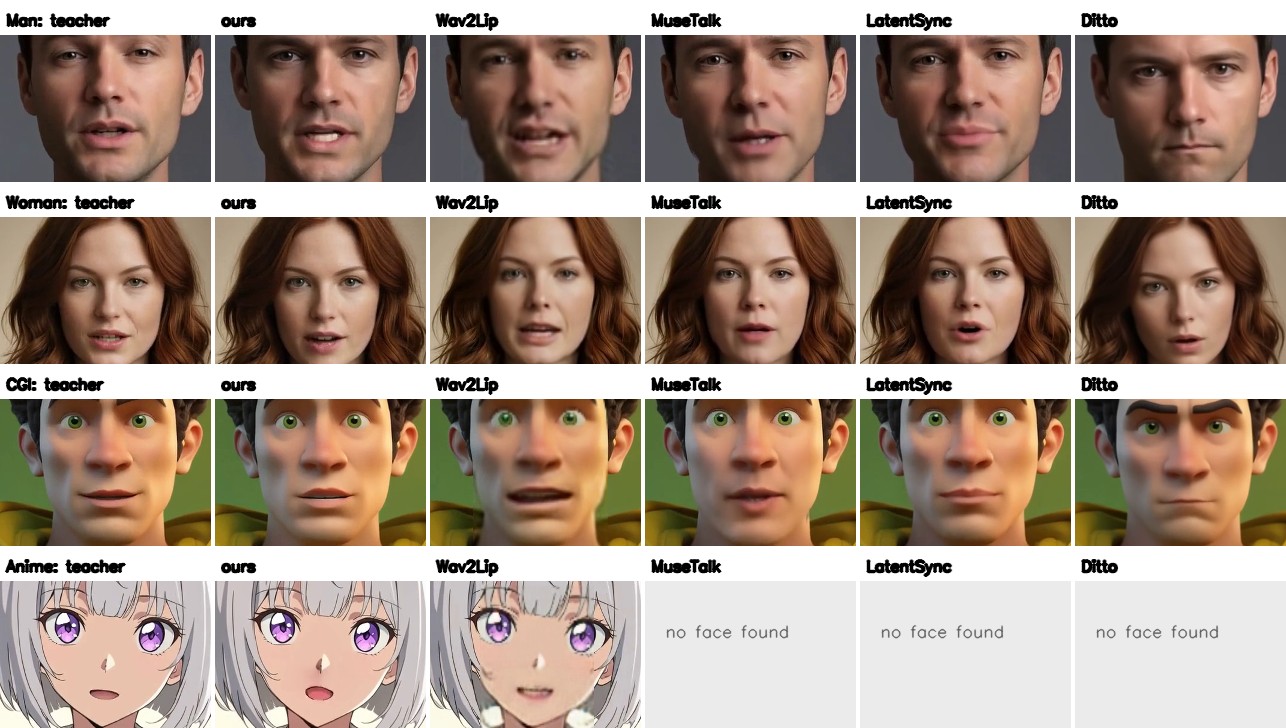}
\caption{The same moment of a held-out clip: teacher, our student and the open-source methods, for each character. Dubbing methods start from a different teacher clip of the character, so head pose differs. On Anime, MuseTalk, LatentSync and Ditto find no face, and Wav2Lip uses a manually given face box.}
\label{fig:app-baselines}
\end{figure*}

We compare with three open-source lip-sync methods that repaint the mouth of an existing video, Wav2Lip~\cite{wav2lip},
MuseTalk~1.5~\cite{musetalk} and LatentSync~1.6~\cite{latentsync}, and with Ditto~\cite{ditto}, a real-time method
that animates a single still image. All use their public weights and default settings, on two held-out clips per
character. Dubbing methods receive the longest training clip of the same character and language as source video;
Ditto receives the same still image as our decoder. Our student is trained for each character, while these are
general models that need no per-character training, so the comparison shows what per-character distillation buys
at a given inference budget rather than a ranking of general methods. \Cref{tab:baselines} gives the results and
\cref{fig:app-baselines} an example.

Our student has the most detailed mouth (Sharp$_m$ 0.92 of the teacher's against 0.38--0.50) and the best
FD$_\text{DINO}$, and is the fastest by a factor of 4.5 over Wav2Lip and 40--60 over MuseTalk and LatentSync, whose
RTF here includes their per-clip face preprocessing. LatentSync and MuseTalk reach a lower FID, as expected when
everything but the mouth is copied teacher footage; Ditto, the only other method that generates the frame from a
still image, has an FID of 25.4 against our 7.9. The two lip-sync measures disagree. With our SyncNet, which was
trained on the teacher's data and supervises our mouth expert, the student is close to the teacher (0.732 against
0.742) and the other methods are far below. With the public SyncNet the order reverses: LatentSync and Wav2Lip, which
are trained against it, score above the teacher itself (LSE-C 8.94 and 8.84 against 7.77), and our student scores
5.88, i.e.\ 76\,\% of the teacher's confidence. A student distilled from a teacher is bounded by the teacher's own
lip sync under a measure that the teacher does not maximise. On Anime, MuseTalk, LatentSync and Ditto stop
because their face detectors find no face, and Wav2Lip runs only with a manually given face box (LSE-C 3.61 on the
one clip the public tracker could follow), while the recipe applies unchanged.

\begin{table*}[t]\centering\small\setlength{\tabcolsep}{4pt}
\caption{Comparison with open-source methods on two held-out clips per character (one Serbian, one English), mean over
the Man, the Woman and CGI; on Anime only Wav2Lip runs, and only with a manually given face box (\cref{tab:baselines_char}).
RTF: generation time on one H200 divided by clip duration, excluding model loading and including each method's face
preprocessing. Dubbing methods (input: audio + video) receive a teacher video of the same character and repaint only its
mouth region, so everything outside the mouth is copied teacher footage, which favours them on Sharp$_f$, FID and
FD$_\text{DINO}$. Frame-by-frame measures against the teacher are omitted, since only our output follows the teacher's
head track. Sync uses our SyncNet, which also supervises our mouth expert and therefore favours our model; LSE-C/D use
the public SyncNet~\cite{syncnet}, against which lip-sync methods such as Wav2Lip are trained. Best in bold where
comparable.}\label{tab:baselines}
\resizebox{\textwidth}{!}{\begin{tabular}{llccccccccc}\toprule
Method & Input & Sharp$_f$\up & Sharp$_m$\up & FID\down & FD$_\text{DINO}$\down & Sync & LSE-C & LSE-D & Dyn & RTF\down\\\midrule
Teacher (InfiniteTalk) & -- & -- & -- & -- & -- & 0.742 & 7.77 & 8.22 & -- & --\\
Ours (full recipe) & audio + still & \textbf{0.92} & \textbf{0.92} & 7.9 & \textbf{0.51} & 0.732 & 5.88 & 9.70 & 0.77 & \textbf{0.073}\\
Wav2Lip~\cite{wav2lip} & audio + video & 0.68 & 0.38 & 10.8 & 2.21 & 0.516 & 8.84 & 7.18 & 0.99 & 0.333\\
MuseTalk~\cite{musetalk} & audio + video & 0.89 & 0.45 & 7.0 & 2.04 & 0.457 & 6.94 & 8.34 & 0.67 & 3.015\\
LatentSync~\cite{latentsync} & audio + video & 0.80 & 0.50 & \textbf{4.9} & 0.60 & 0.335 & 8.94 & 6.71 & 0.81 & 4.266\\
Ditto~\cite{ditto} & audio + still & 0.36 & 0.45 & 25.4 & 3.04 & 0.248 & 7.24 & 8.30 & 0.50 & 0.717\\
\bottomrule\end{tabular}}\end{table*}

\begin{table*}[tp]\centering\small\setlength{\tabcolsep}{4pt}
\caption{Comparison with open-source methods per character (two held-out clips each); columns as in
\cref{tab:baselines}. On Anime, MuseTalk, LatentSync and Ditto find no face, and Wav2Lip needs a manually given face
box; LSE-C/D are not available there because the public pipeline's face tracker finds no face.}\label{tab:baselines_char}
\resizebox{\textwidth}{!}{\begin{tabular}{llccccccccc}\toprule
Method & Input & Sharp$_f$\up & Sharp$_m$\up & FID\down & FD$_\text{DINO}$\down & Sync & LSE-C & LSE-D & Dyn & RTF\down\\\midrule
\multicolumn{11}{l}{\emph{Man}}\\
Teacher (InfiniteTalk) & -- & -- & -- & -- & -- & 0.751 & 8.88 & 7.53 & -- & --\\
Ours (full recipe) & audio + still & \textbf{0.91} & \textbf{0.96} & 10.0 & \textbf{0.72} & 0.723 & 6.78 & 9.08 & 0.75 & \textbf{0.084}\\
Wav2Lip~\cite{wav2lip} & audio + video & 0.64 & 0.40 & 9.0 & 2.76 & 0.484 & 8.60 & 7.63 & 0.94 & 0.336\\
MuseTalk~\cite{musetalk} & audio + video & 0.85 & 0.43 & 5.5 & 2.66 & 0.499 & 7.18 & 8.28 & 0.65 & 3.034\\
LatentSync~\cite{latentsync} & audio + video & 0.80 & 0.49 & \textbf{3.9} & 0.87 & 0.324 & 9.07 & 6.88 & 0.82 & 4.268\\
Ditto~\cite{ditto} & audio + still & 0.42 & 0.53 & 19.0 & 3.68 & 0.218 & 8.30 & 7.37 & 0.52 & 0.735\\
\midrule
\multicolumn{11}{l}{\emph{Woman}}\\
Teacher (InfiniteTalk) & -- & -- & -- & -- & -- & 0.774 & 7.96 & 7.84 & -- & --\\
Ours (full recipe) & audio + still & \textbf{0.99} & \textbf{0.94} & 6.8 & \textbf{0.37} & 0.754 & 5.35 & 9.91 & 0.81 & \textbf{0.069}\\
Wav2Lip~\cite{wav2lip} & audio + video & 0.89 & 0.45 & 5.2 & 1.06 & 0.528 & 8.74 & 7.15 & 0.97 & 0.337\\
MuseTalk~\cite{musetalk} & audio + video & 0.94 & 0.64 & 5.3 & 0.85 & 0.538 & 7.49 & 7.78 & 0.78 & 2.956\\
LatentSync~\cite{latentsync} & audio + video & 0.96 & 0.62 & \textbf{5.1} & 0.41 & 0.350 & 8.90 & 6.66 & 0.87 & 4.269\\
Ditto~\cite{ditto} & audio + still & 0.36 & 0.53 & 24.5 & 2.56 & 0.270 & 8.12 & 7.47 & 0.49 & 0.713\\
\midrule
\multicolumn{11}{l}{\emph{CGI}}\\
Teacher (InfiniteTalk) & -- & -- & -- & -- & -- & 0.702 & 6.49 & 9.30 & -- & --\\
Ours (full recipe) & audio + still & 0.85 & \textbf{0.88} & 6.7 & \textbf{0.45} & 0.719 & 5.50 & 10.10 & 0.76 & \textbf{0.065}\\
Wav2Lip~\cite{wav2lip} & audio + video & 0.51 & 0.30 & 18.2 & 2.81 & 0.535 & 9.19 & 6.77 & 1.06 & 0.325\\
MuseTalk~\cite{musetalk} & audio + video & \textbf{0.88} & 0.28 & 10.2 & 2.63 & 0.335 & 6.15 & 8.96 & 0.59 & 3.054\\
LatentSync~\cite{latentsync} & audio + video & 0.65 & 0.38 & \textbf{5.7} & 0.51 & 0.332 & 8.86 & 6.60 & 0.75 & 4.261\\
Ditto~\cite{ditto} & audio + still & 0.29 & 0.30 & 32.6 & 2.89 & 0.257 & 5.29 & 10.07 & 0.50 & 0.702\\
\midrule
\multicolumn{11}{l}{\emph{Anime}}\\
Teacher (InfiniteTalk) & -- & -- & -- & -- & -- & 0.447 & -- & -- & -- & --\\
Ours (full recipe) & audio + still & \textbf{0.79} & \textbf{0.82} & \textbf{8.9} & \textbf{0.51} & 0.486 & -- & -- & 1.14 & \textbf{0.075}\\
Wav2Lip~\cite{wav2lip} & audio + video & 0.52 & 0.04 & 32.6 & 2.06 & 0.187 & -- & -- & 2.19 & 0.289\\
\bottomrule\end{tabular}}\end{table*}

\section{Further figures}
\label{app:figs}
\begin{figure*}[tp]\centering
\includegraphics[width=0.49\textwidth]{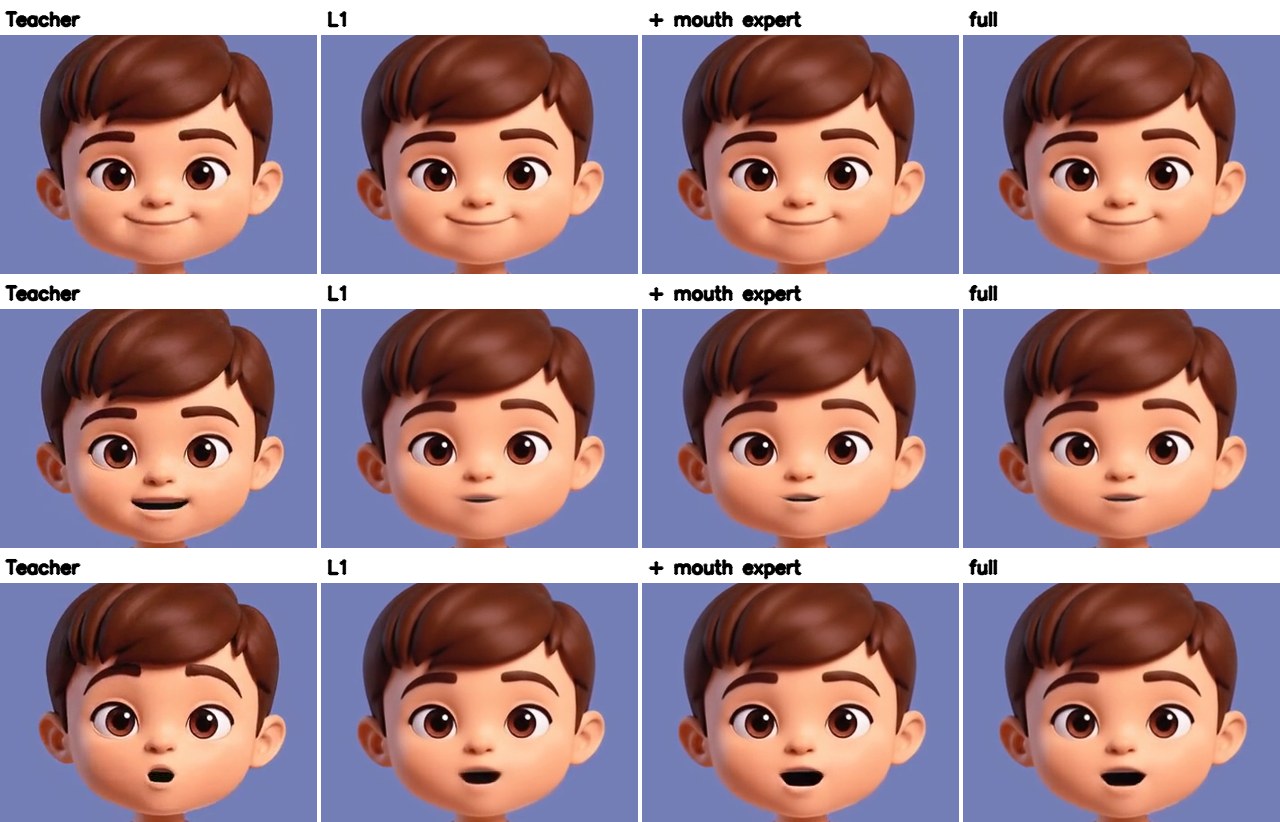}\hfill
\includegraphics[width=0.49\textwidth]{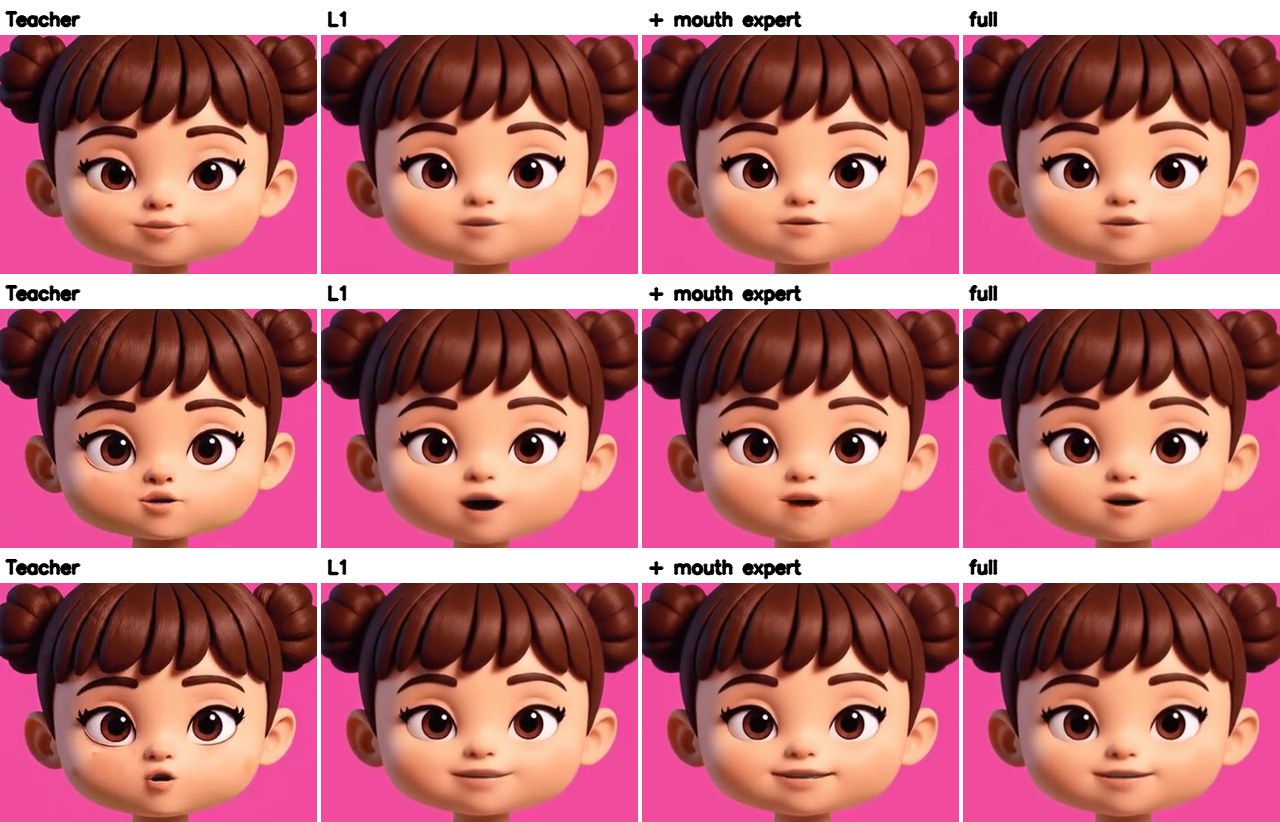}
\caption{Studio presenters (\cref{tab:mr}): teacher, L1, + mouth expert, + decoder on hybrid latents.}
\label{fig:app-presenters}
\end{figure*}

\begin{figure*}[tp]\centering
\includegraphics[width=\textwidth]{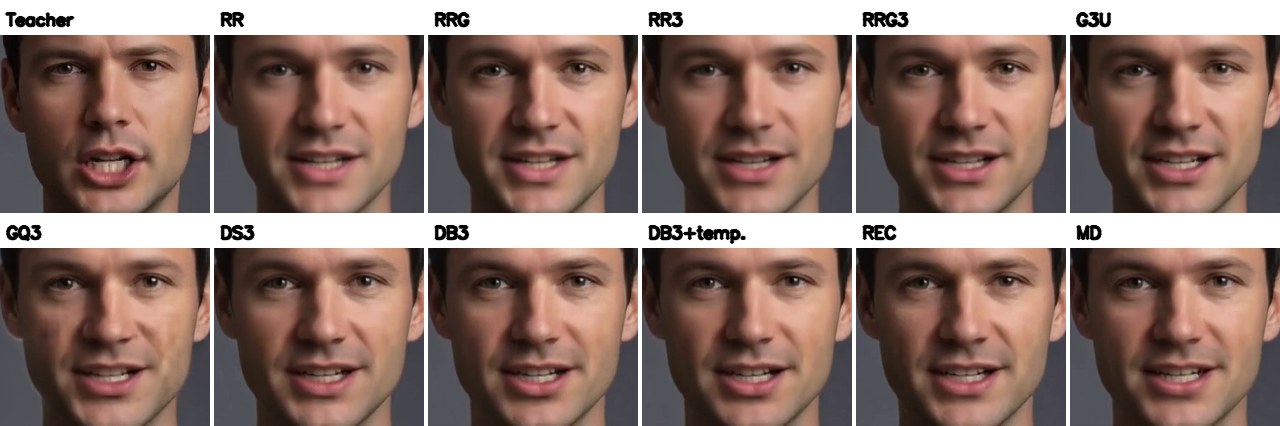}\\[4pt]
\includegraphics[width=\textwidth]{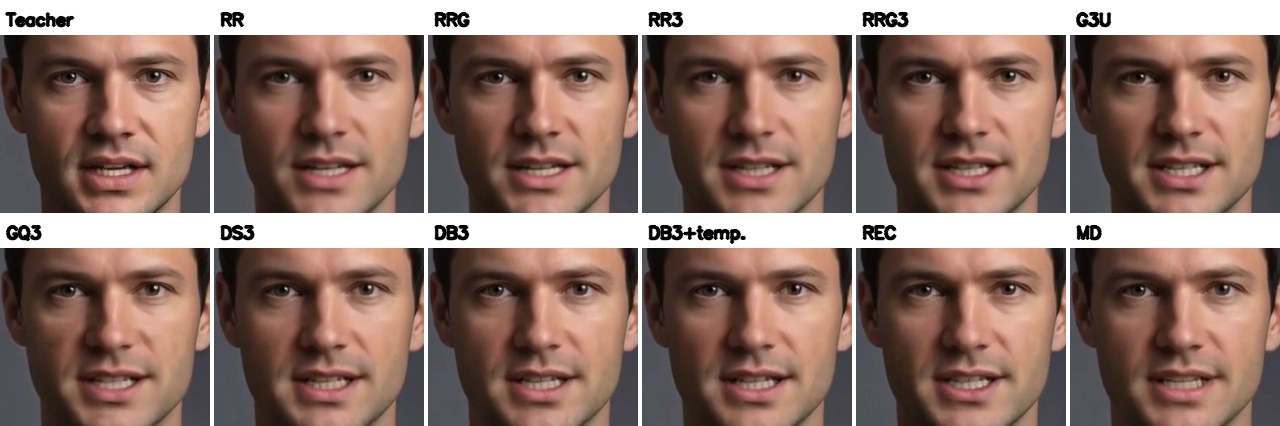}
\caption{Decoder variants of \cref{tab:dec} on the Man at two moments of a held-out clip.}
\label{fig:app-dec}
\end{figure*}

\begin{figure*}[tp]\centering
\includegraphics[width=0.49\textwidth]{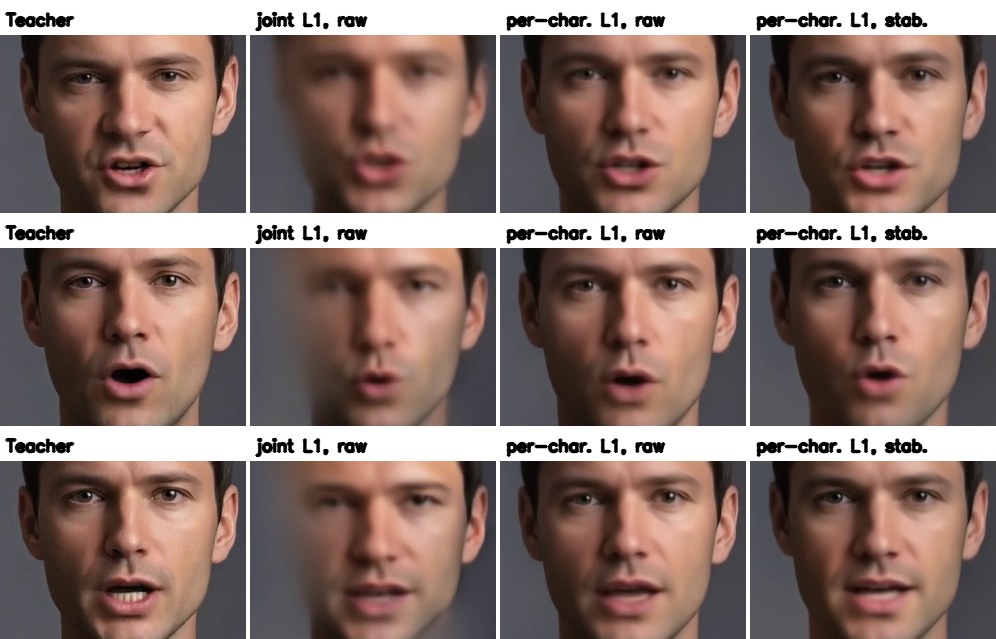}\hfill
\includegraphics[width=0.49\textwidth]{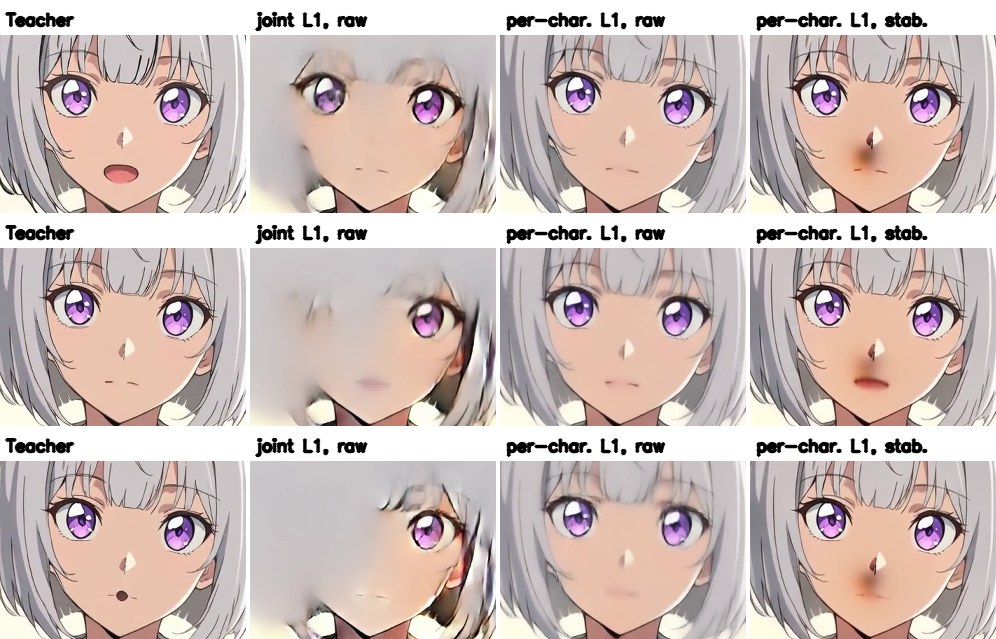}
\caption{L1 step models of \cref{tab:stab} (autoencoder decoder, no mouth expert) on the Man (left) and Anime
(right): teacher, joint model on raw frames, per-character model on raw frames, per-character model on stabilised
frames.}
\label{fig:app-l1}
\end{figure*}

\begin{figure*}[tp]\centering
\includegraphics[width=0.24\textwidth]{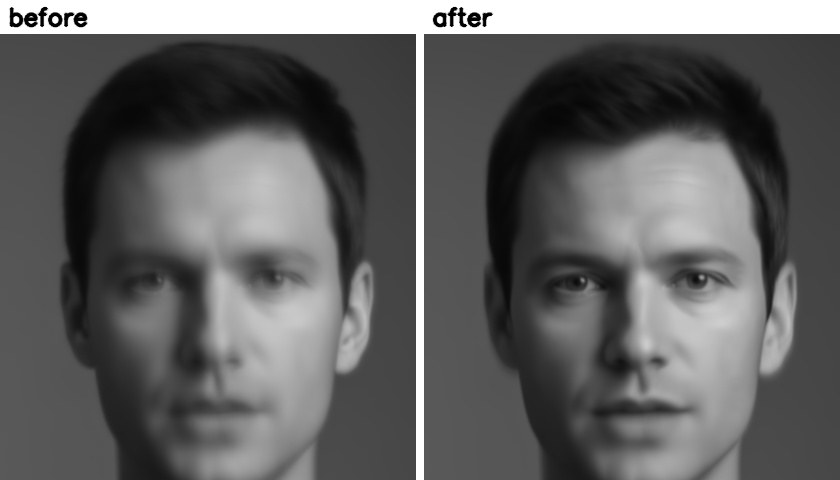}\hfill
\includegraphics[width=0.24\textwidth]{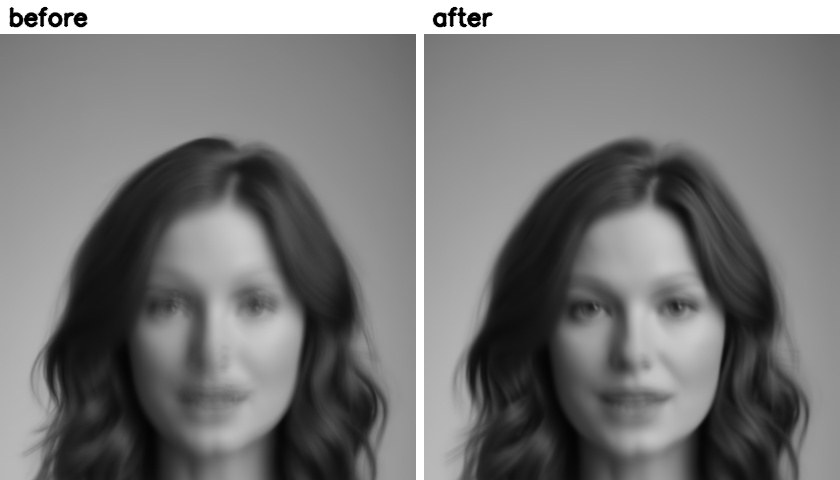}\hfill
\includegraphics[width=0.24\textwidth]{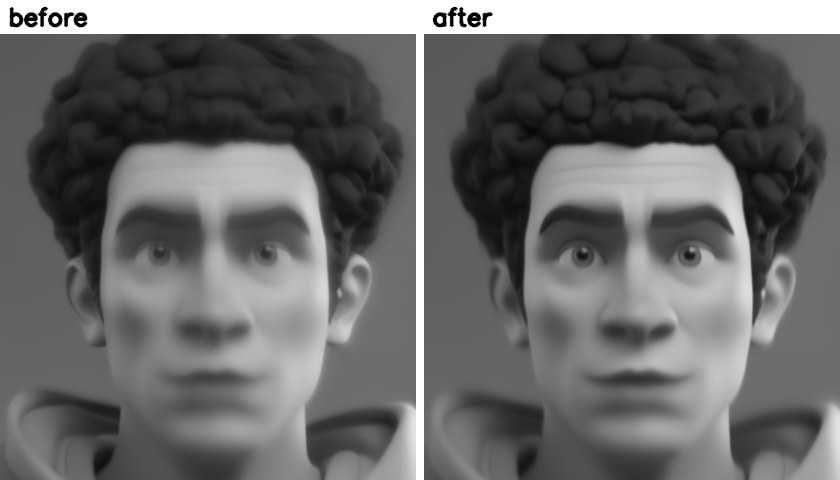}\hfill
\includegraphics[width=0.24\textwidth]{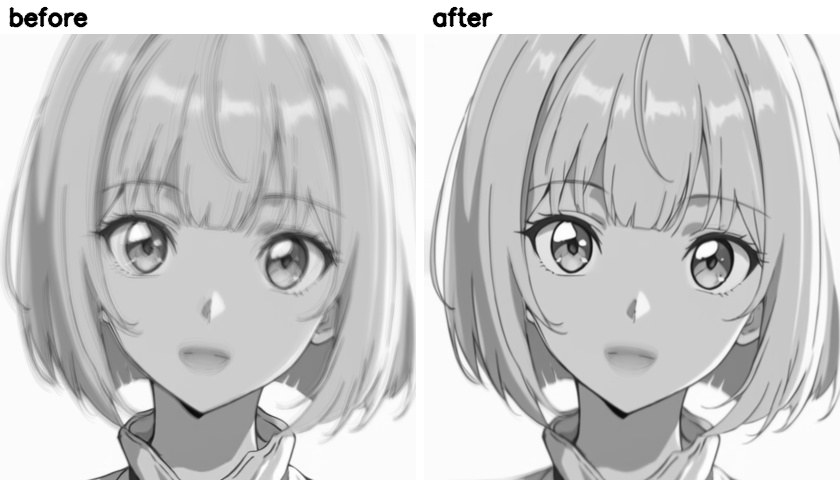}
\caption{Mean frame of a held-out clip before (left half of each panel) and after (right half) head stabilisation
for the Man, the Woman, CGI and Anime; a sharp mean frame means that the head stays in place.}
\label{fig:app-stab}
\end{figure*}

\Cref{fig:app-stages-man,fig:app-stages-cgi} show the stages of the recipe on the four new characters at three
moments of a held-out clip, \cref{fig:app-mouths} the mouth at six moments, and \cref{fig:app-strips} the full
recipe over whole clips next to the teacher. \Cref{fig:app-regions} shows the automatically found regions and
\cref{fig:app-presenters} the two presenters. \Cref{fig:app-dec} compares the decoder variants of \cref{tab:dec}
and \cref{fig:app-l1} the L1 step models of \cref{tab:stab}; \cref{fig:app-stab} shows the effect of stabilisation
on the mean frame of a clip.


\end{document}